\documentclass[10pt,twocolumn,letterpaper]{article}

\usepackage[pagenumbers]{cvpr} 
\usepackage{booktabs,multirow,graphicx}
 \usepackage{booktabs,tabularx}
\usepackage{nicematrix}
\usepackage{float}
\usepackage[table]{xcolor}
\definecolor{mintgreen}{HTML}{E5F5ED}
\usepackage{marvosym}

\usepackage{cuted} 

\usepackage{currfile} 

\usepackage{caption} 
\definecolor{cvprblue}{rgb}{0.21,0.49,0.74}
\usepackage[pagebackref,breaklinks,colorlinks,allcolors=cvprblue]{hyperref}

\def\confName{CVPR}
\def\confYear{2027}

\title{
EverWorld: Explore, Interact, and Revisit a Persistent World in Long-Horizon Video Generation}

\author{
Zongli Ye\textsuperscript{1,\ensuremath{\dagger}}
\quad
Youyu Chen\textsuperscript{2,\ensuremath{\dagger}}
\quad
Mingyuan Zhang\textsuperscript{3}
\quad
Dave Zhenyu Chen\textsuperscript{3}
\quad
Xiangyu Yue\textsuperscript{1,\Letter}\\
\textsuperscript{1}MMLab, The Chinese University of Hong Kong
\\
\textsuperscript{2}Harbin Institute of Technology
\quad
\textsuperscript{3}Huawei Noah Research Institute
\\[0.5em]
{\small
\textbf{Project Page: }
\url{https://goya-ye.github.io/Everworld_page/}
}
}

\begin{document}
\maketitle
\begingroup
  \renewcommand{\thefootnote}{\ensuremath{\dagger}}
  \footnotetext{Work done at Huawei Technologies Ltd.}
  \renewcommand{\thefootnote}{\Letter}
  \footnotetext{Corresponding author.}
\endgroup
\begingroup
\setlength{\stripsep}{6pt}

\begin{strip}
\vspace{-40pt}
    \centering
    \includegraphics[width=\linewidth]{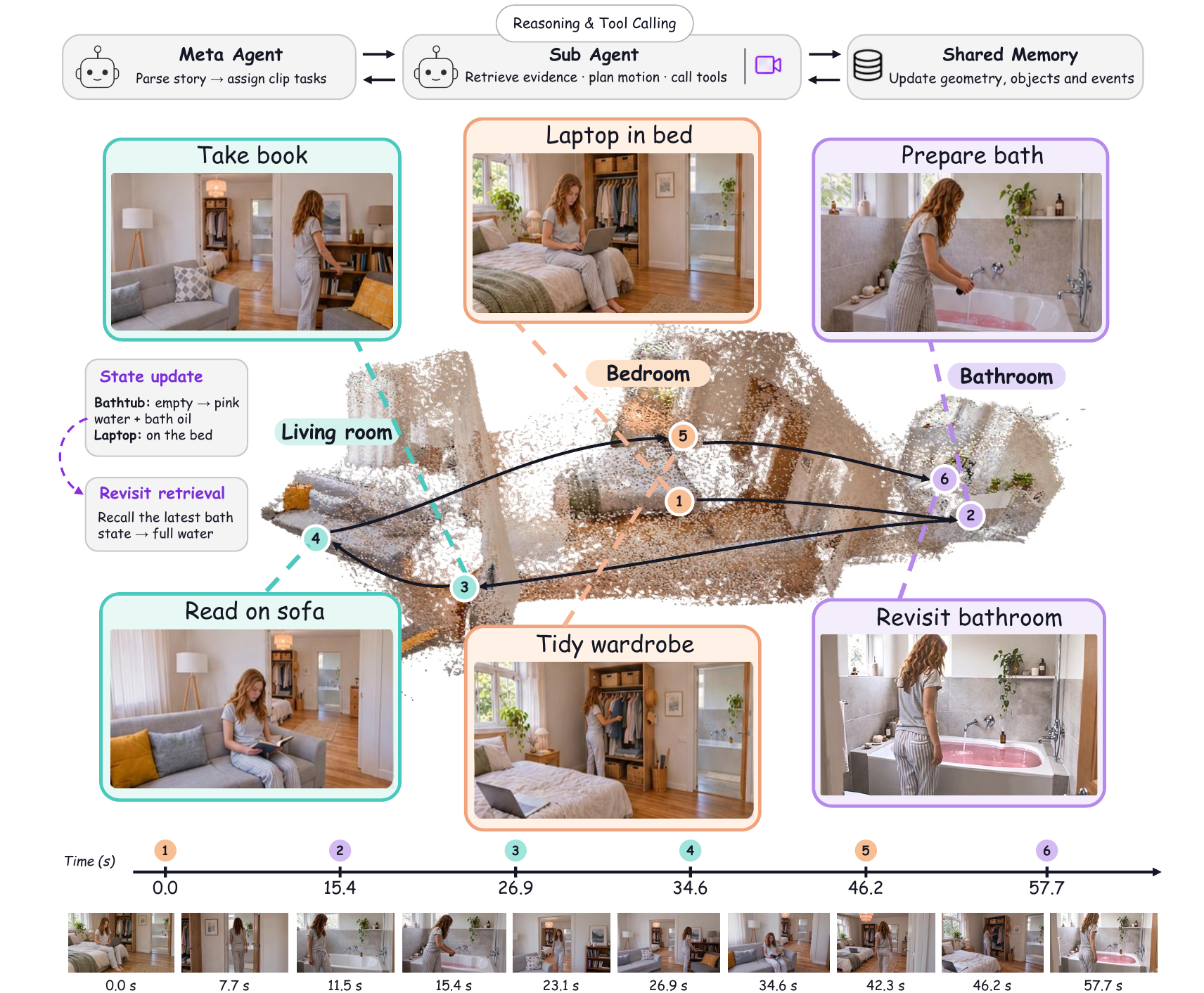}
    \captionsetup{hypcap=false}
    \captionof{figure}{\textbf{EverWorld generates continuous long takes in a shared, evolving world}. Agents retrieve evidence and plan spatial routes using shared geometric and event memories, preserving spatial context while accounting for state changes. The example shows a character starting a bath, testing the water, and reducing the faucet flow before visiting other rooms. She later returns to the same bathroom to find the tub filled with pink water.}
    \label{fig:teaser}
    \captionsetup{hypcap=true}
\end{strip}

\endgroup
\begin{abstract}
Agentic video generation systems can organize extended narratives, but sustaining a continuous long take requires their decisions to remain grounded in a shared, evolving world. The camera must traverse compatible spaces, revisits must preserve interaction outcomes, and historical images must be assessed for both spatial relevance and state validity. We introduce EverWorld, a hierarchical agentic system for continuous long-form video generation with shared geometric and dynamic event memories. A Meta agent organizes user requests into segment tasks, and Sub agents retrieve complementary evidence from this shared memory to guide each generation. Static geometry provides spatial guidance, while historical keyframes supply state evidence whose validity is assessed for the current task. Independent review provides feedback for refinement, and delivered clips update the shared memory with observed geometry, events, and asset states. Through this cycle of retrieving shared memory, generating video from valid evidence, and updating memory from observed outcomes, EverWorld can build continuous journeys across exploration, interaction, and revisits.
\end{abstract}    
\section{Introduction}
\label{sec:intro}

Agentic video generation systems use agents to plan video segments, select visual references, and coordinate generation tools to produce long-form videos~\cite{wu2025automated, huang2026vimax, lin2023videodirectorgpt, yuan2024mora}. 
 However, coordinating these components does not by itself ensure that successive events take place within the same persistent world. Planning must connect actions through a consistent environment, visual references must reflect both its spatial structure and its changing contents, and generation outcomes must inform subsequent segments. Across movement, interactions, and revisits, the system must preserve established surroundings while accounting for changes caused by earlier actions. We focus on how agents maintain and use shared world memory for long-form video generation. Our goal is to sustain a persistent world across generated segments, allowing continuous travel through connected spaces, consistent revisits to earlier locations, and lasting effects of interactions.

This setting couples three requirements.
\textbf{Spatial relationships} must remain consistent as the agent
organizes exploration and revisits, so that movement follows
established connections and returning views agree with previously
observed layouts.
\textbf{State persistence} requires interaction outcomes to carry
across segments, so that later visits reflect earlier changes to
objects and their surroundings.
\textbf{Evidence validity} connects both requirements to memory use:
historical observations may preserve useful spatial information
even after some depicted object states have changed.
The agent must therefore assess which parts of a reference remain
applicable, retaining evidence of stable structure while updating
or excluding outdated states.
Together, these requirements make shared memory an evolving basis
for planning and generation.

\begin{figure}[t]
    \centering
    \includegraphics[width=\linewidth]{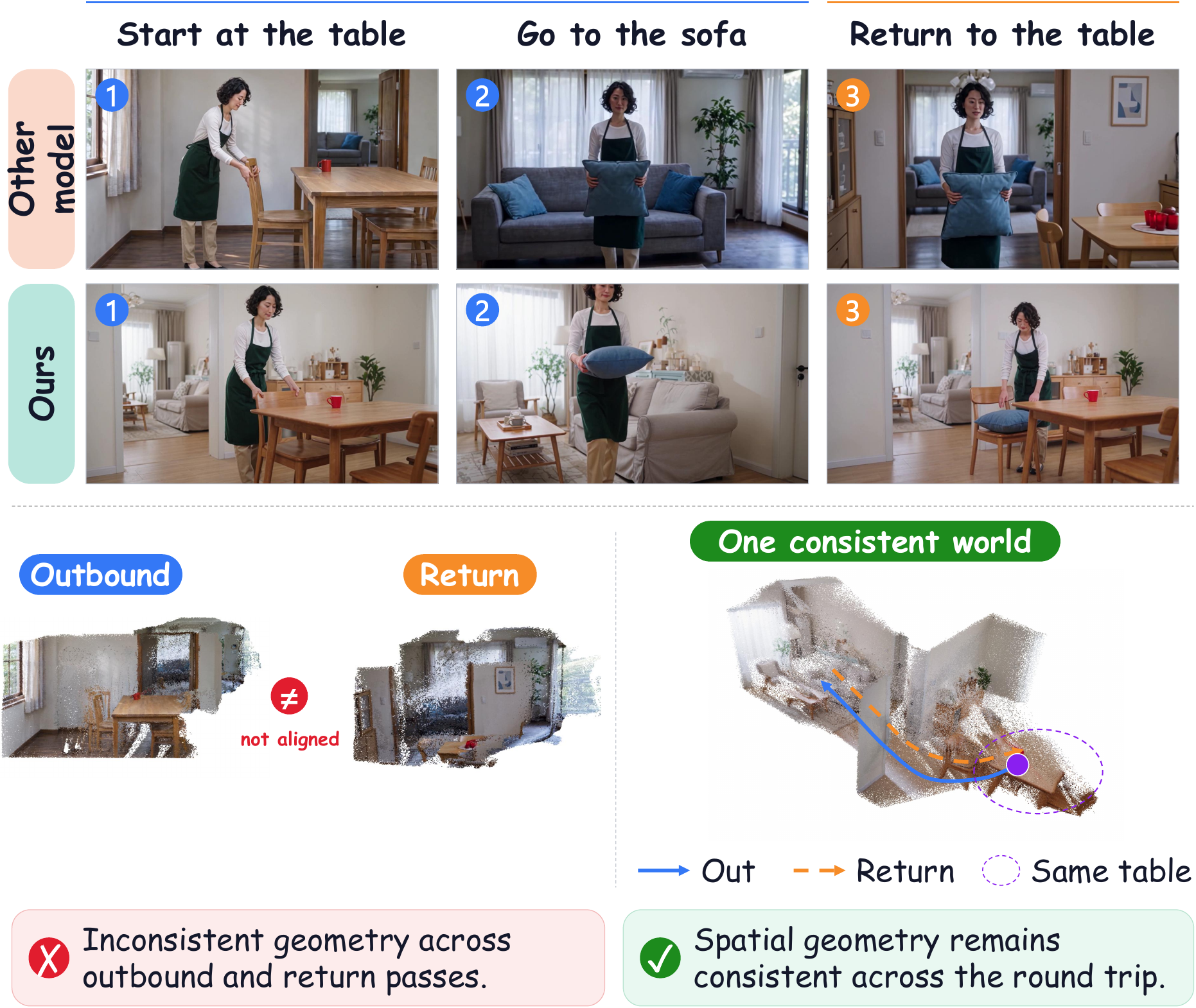}
    \caption{Spatial consistency during exploration and revisits.
  Left: a baseline produces incompatible scene geometry between
  outbound and return passes. Right: EverWorld maintains a coherent
  spatial environment throughout the round trip. Point clouds
  visualize the reconstructed geometry of the generated sequences.}
    \label{fig:intro}
\end{figure}

Long video generators extend temporal horizons and improve sequential
generation~\cite{henschel2025streamingt2v,huang2026self,yang2025longlive},
while visual memory retains context across
shots~\cite{zhang2025storymem,zhao2025moviedreamer}.
Agentic approaches introduce task planning and
refinement~\cite{wu2025automated,huang2026vimax,yuan2024mora},
but organizing segment tasks leaves spatial connections and persistent
interaction outcomes to be coordinated across their outputs.
Spatial or event memory provides evidence for later
generation~\cite{xiao2026worldmem,li2025vmem,zhao2026spatia,yu2026mosaicmem,wang2026any}.
The remaining gap concerns how these capabilities work together:
recalling a location does not establish a coherent route to it,
and retrieving a relevant image does not ensure that its object
states remain valid. Directly reusing historical views may restore
a familiar layout while also reintroducing obsolete object states.
Meeting these requirements calls for linking spatial planning
with evidence selection as the environment changes, while using
generated outcomes to inform subsequent decisions.

We introduce \textbf{EverWorld}, a hierarchical agentic system for
continuous long-form video generation built on shared geometric
and event memory.
A Meta agent coordinates exploration, interaction, and revisit tasks,
while Sub agents inspect shared observations, retrieve references,
and plan spatial routes through reasoning and tool
calls~\cite{yao2022react}.
Geometric memory records spatial structure and connections between
locations, while event memory links asset states to interactions
and supporting keyframes.
Geometric projections provide visual route guidance, and historical
references are selected, processed, or excluded according to their
spatial role and current asset states.

Independent review checks generated events, spatial continuity,
and state consistency, providing feedback for
refinement~\cite{shinn2023reflexion}.
The delivered clips then update shared memory with observed events,
supporting keyframes, and newly reconstructed static geometry aligned
with the existing world.
These updates carry spatial context and interaction outcomes into
subsequent tasks, allowing later agents to build on earlier results.
The resulting loop connects memory retrieval, planning, generation,
and verification to sustain an evolving world across segments.
Our contributions are threefold:
\begin{enumerate}
\item \textbf{A hierarchical agent system for persistent world generation}
that coordinates exploration, interaction, and revisits across
video segments through shared world memory.

\item \textbf{Shared geometric and event memory}
that connects spatial observations with asset states and supporting
keyframes, retaining both the environment and the effects of
interactions for subsequent tasks.

\item \textbf{Agent reasoning over evolving memory}
that couples route planning with reference retrieval and preparation,
then uses verification and generated observations to refine outputs
and update the world available to later agents.
\end{enumerate}
\section{Related Work}
\label{sec:related_work}
\noindent\textbf{Long video generation.}
Prior work extends video duration through streaming and sequential
generation, addressing sampling, context compression, and error
accumulation~\cite{henschel2025streamingt2v,yang2025longlive,chen2025skyreels,huang2026self,li2026stable}.
Narrative and visual memory further preserve context across
generated shots~\cite{zhang2025storymem,zhao2025moviedreamer}.
Our target extends beyond temporal continuation or visual recurrence:
successive segments must remain compatible with connected spaces
and previously observed interaction outcomes. We therefore organize
generation around shared spatial and event memory, so that later
segments reflect both the established environment and its changes.

\noindent\textbf{Agentic generation and feedback.}
Prior systems coordinate video generation through scene planning
and hierarchical task organization~\cite{wu2025automated,huang2026vimax,lin2023videodirectorgpt,long2024videostudio}
and multi-agent collaboration~\cite{yuan2024mora,hu2024storyagent,zheng2024videogen,xu2025filmagent,xie2024dreamfactory}.
Tool-based reasoning and feedback-guided
refinement~\cite{yao2022react,schick2023toolformer,shinn2023reflexion,madaan2023self,huang2026genmac}
support evidence gathering and output revision.
We build on these mechanisms to couple decisions across segments:
agents inspect shared observations to plan movement and prepare
references, while verification feeds revisions back into generation.
Delivered outcomes then update the memory available to subsequent
tasks, linking local refinement to persistent world maintenance.

\noindent\textbf{Persistent world representations.}
Camera conditioning and explicit
geometry~\cite{ren2025gen3c,he2024cameractrl,he2025cameractrl,zhang2025world,gu2026worldcraft,yu2024viewcrafter}
constrain generated viewpoints, while spatial memories associate
observations with locations, accommodate world
updates~\cite{xiao2026worldmem,li2025vmem,zhao2026spatia,yu2026mosaicmem},
and support history
retrieval~\cite{po2025long,oshima2025worldpack,yi2026worldkv,wu2026addressable}.
Agent memory also organizes evolving experiences for later
use~\cite{park2023generative,xu2026mem}.
ATAS integrates registered geometry, event observations, and
validation within a prescribed generation workflow~\cite{wang2026any}.
Our distinction lies in how agents jointly use this evidence:
planned routes guide retrieval, retrieved views clarify spatial
connections, and recorded asset states determine reference
applicability. Agents therefore select,
process, or exclude references according to both their spatial
role and their validity for the current task.
\section{Method}
\label{sec:method}

\begin{figure*}[!t]
  \centering
  \includegraphics[width=\textwidth]{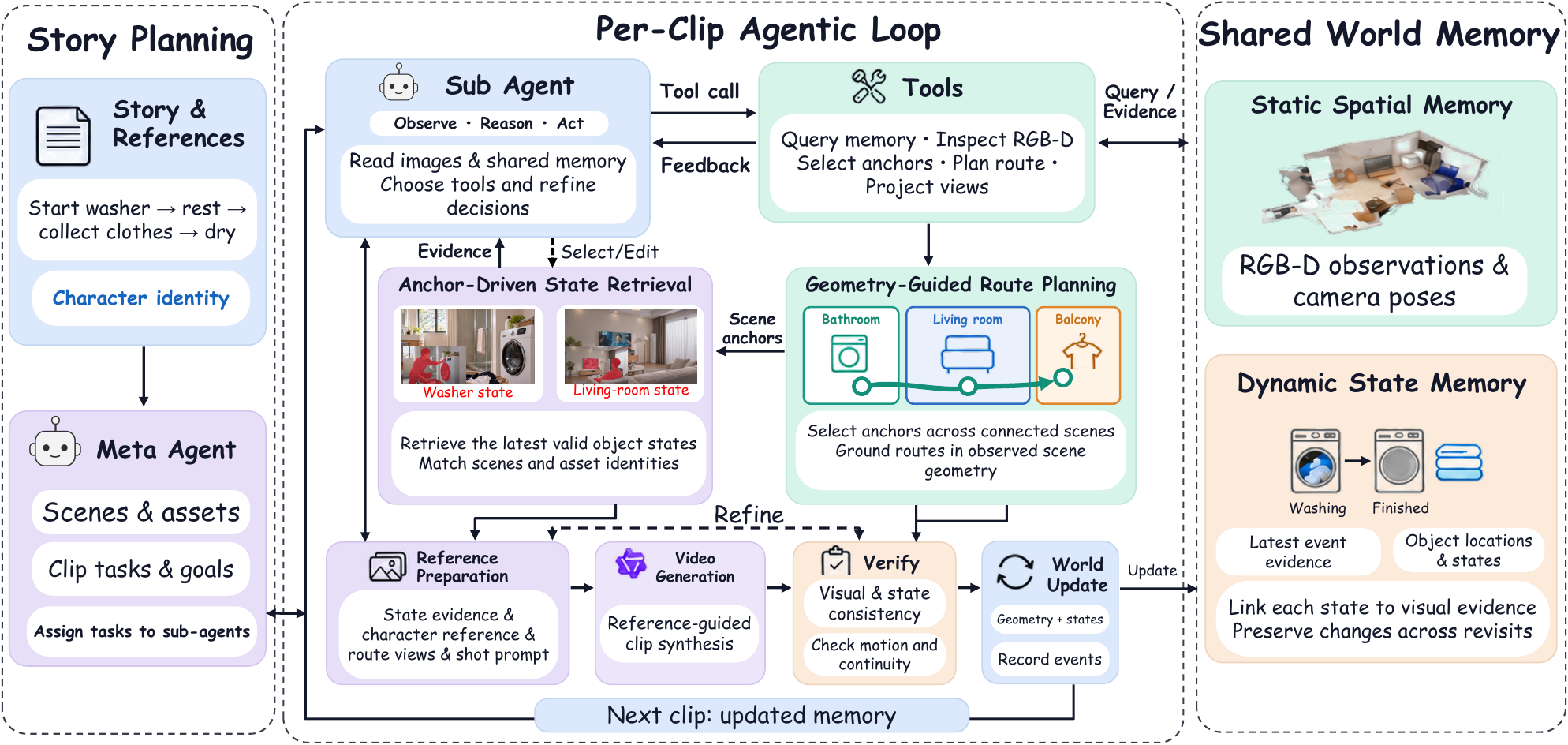}
  \caption{\textbf{EverWorld pipeline.} The central agent loop
  connects user-requested events to shared spatial and dynamic memories
  (right). Solid arrows show execution and evidence flow; dashed arrows
  show reference processing and refinement. The laundry example
  illustrates travel across connected spaces and the reuse of recorded
  object states on return. Each clip adds observations for later tasks.}
  \label{fig:pipeline}
\end{figure*}

\subsection{Overview}
EverWorld generates continuous long-form video through agents that build and maintain a shared world. A user request $S$ can range from a brief story outline to detailed instructions. The Meta agent preserves explicit requirements and develops unspecified details into ordered tasks $q_t$, including events, scenes, changing assets, and durations. Sub agents execute these tasks by inspecting memory, planning movement, selecting references, and generating clips $V_1,\ldots,V_T$. Generated observations then update the memory used by later tasks. Figure~\ref{fig:pipeline} illustrates this loop across connected spaces, interactions, and revisits. After $t$ clips, the shared memory is

\begin{equation}
\begin{gathered}
\mathcal{M}_t = (\mathcal{G}_t,\mathcal{E}_t),\\
\mathcal{G}_t = (\mathcal{O}_t,\mathcal{B}_t),\qquad
\mathcal{E}_t = (\mathcal{A}_t,\mathcal{L}_t).
\end{gathered}
\label{eq:world_memory}
\end{equation}

Spatial memory $\mathcal G_t$ stores registered RGB-D observations $\mathcal O_t$ and environment frames $\mathcal B_t$. Dynamic memory $\mathcal E_t$ stores asset records $\mathcal A_t$, events, and supporting keyframes $\mathcal L_t$. This scene/event distinction~\cite{wang2026any} separates reusable spatial structure from changing contents. Agents decide which evidence remains valid and how it should guide the next generation.

\subsection{Maintaining Shared Memory}

\textbf{Spatial memory.} We reconstruct clips with VGGT-$\Omega$~\cite{wang2026vggt}, retaining RGB, depth, camera intrinsics, poses, and static-region masks. Successive reconstructions share a boundary frame for alignment in a common coordinate system. SAM 3~\cite{carion2026sam} excludes people and identified dynamic assets, including objects expected to change later. The remaining points support navigation and projection.

For each observed scene, the agent also maintains an environment frame. It compares new views with the saved image, favoring broad coverage and clear layout. These frames preserve appearance details that sparse geometry may not recover.

\noindent\textbf{Dynamic memory.} Each asset has a stable identity and a state record:

\begin{equation}
\mathcal A_t=\{(a,s_a,z_a,F_a,\nu_a)\},
\end{equation}

where $a$ identifies the asset, $s_a$ its recorded scene, $z_a$ its state, $F_a$ its state keyframes, and $\nu_a$ its visibility. An absent object retains its identity and last observed state.

The agent inspects an interaction and its result before recording a change. It links clear post-action keyframes to the assets they depict. One frame can refresh evidence for several assets without changing every state description. Validity is checked per asset, since a frame may contain both current and outdated states. Event records link changes to scenes, assets, and evidence frames, allowing later agents to recover relevant history. Older observations remain available for spatial reasoning after their state evidence is superseded.

\subsection{Memory Retrieval and Spatial Planning}
The Sub agent interleaves reasoning and tool calls~\cite{yao2022react}
to retrieve records, inspect RGB-D observations, and extract video frames.
At tool step $k$, it selects:

\begin{equation}
     u_{t,k}=\pi_{\mathrm{Sub}}(q_t,\mathcal M_{t-1},h_{t,k})
\end{equation}

where $\pi_{\mathrm{Sub}}$ is the Sub agent's decision policy,
$u_{t,k}$ is its selected tool call at step $k$ of task $t$,
and $h_{t,k}$ contains prior tool calls and returned observations
for that task. The agent inspects images before using their contents as spatial evidence. This loop determines camera anchors, reference route viewpoints $\Pi_t$, selected references $\mathcal R_t$, and a generation prompt $p_t$.

Planning starts at the preceding clip's estimated ending pose.
The agent inspects passages and the destination, selecting historical
camera positions or spatial anchors grounded in visible geometry.
These define reference viewpoints $\Pi_t$ along the intended route.
Revisits use observed routes and viewing directions, while exploration
extends through visible connections toward unseen regions.
When geometric guidance is needed, we render the accumulated
static point cloud from these viewpoints:
\begin{equation}
 C_t^{\mathrm{geo}}=
 \operatorname{Render}\!\left(\mathcal P(\mathcal O_{t-1}),\Pi_t\right),
\end{equation}
where $\mathcal P$ recovers static points from registered observations
and $C_t^{\mathrm{geo}}$ is the resulting guidance video.

The anchors also guide retrieval of environment frames and asset-state
evidence. These references provide complementary layout, connection,
and state information: an older wide view may explain a passage,
while a recent close view establishes an object's state.
The agent selects references by task relevance, coverage, and state
validity within the generator's input budget, avoiding redundant views.
Thus, routes guide retrieval, and retrieved evidence clarifies
spatial connections.

\begin{figure*}[t]
  \centering
  \includegraphics[width=\textwidth]{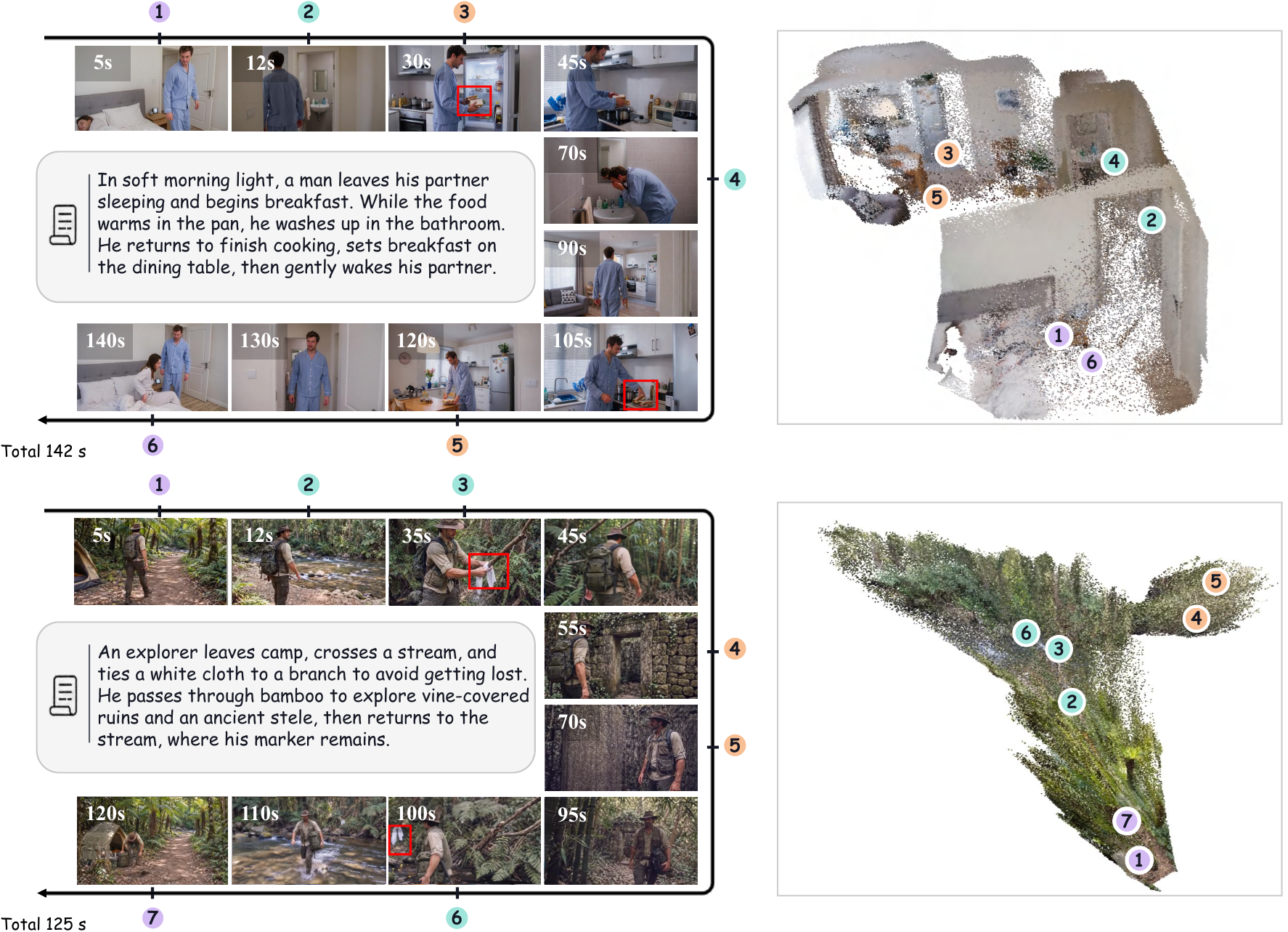}
  \caption{Long video generation with EverWorld.
  \textcolor{red}{Red boxes} highlight remembered object states;
  numbered markers link selected moments to locations in the
  accumulated scene point clouds. These longer examples are
  presented separately from the quantitative test set.}
  \label{fig:long_generation}
\end{figure*}

\subsection{Generation, Verification, and Updates}

\begin{figure*}[t]
  \centering
  \includegraphics[width=\textwidth]{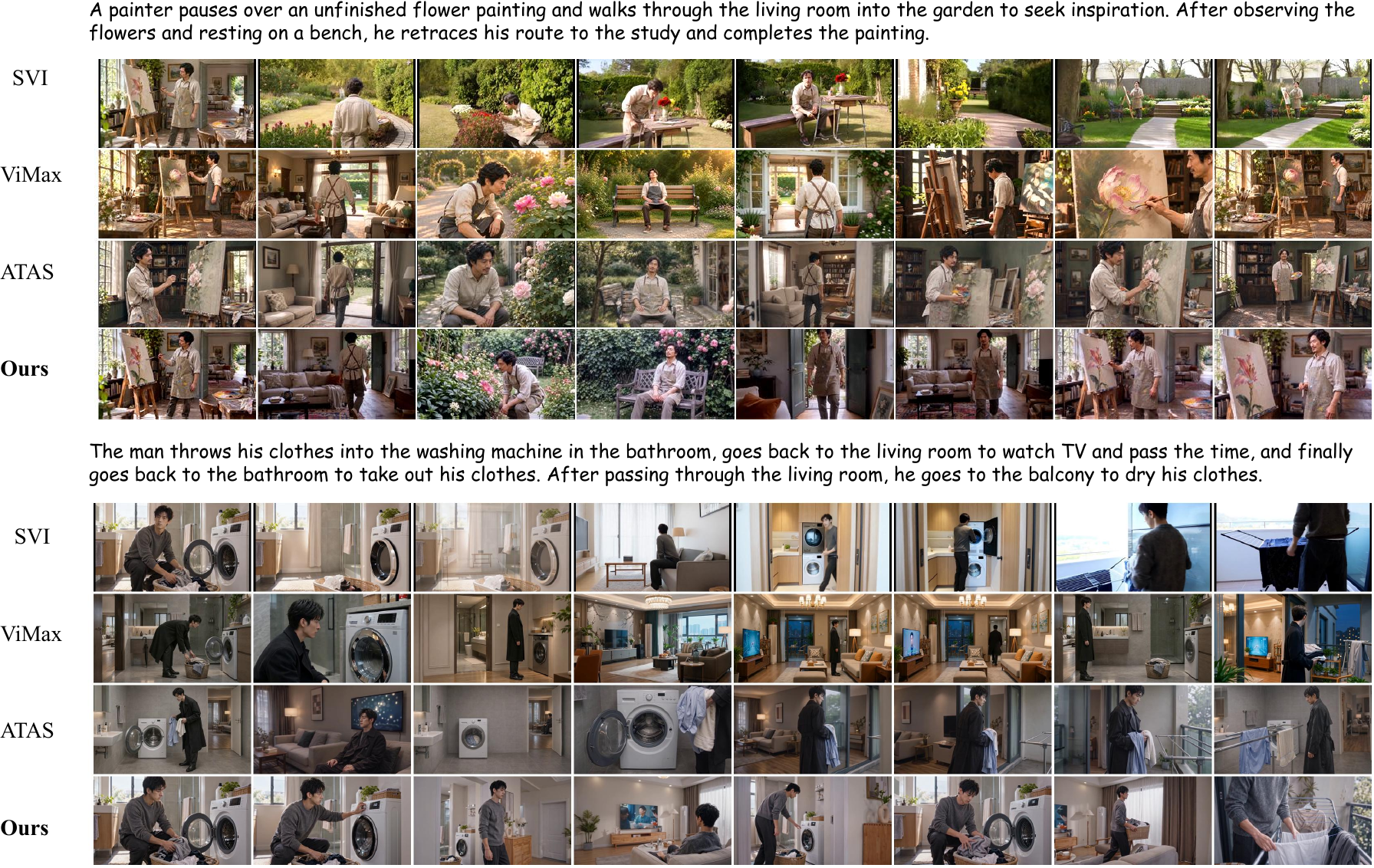}
  \caption{Qualitative comparison on two scenarios involving interactions,
traversal, and revisits: painting (top) and laundry (bottom).
Screenplays appear above each example; frames in each row follow
chronological order.}
  \label{fig:qualitative_comparison}
\end{figure*}
The agent prepares the selected references by removing historical
actors or correcting outdated object states using inspected evidence.
Processed references guide generation, while delivered clips
provide observations for memory updates.
The next clip is generated as
\begin{equation}
 V_t=\mathcal G\!\left(p_t,c_t,\widetilde{\mathcal R}_t,
 C_t^{\mathrm{geo}}\right),
\end{equation}
where $c_t$ contains user-provided conditions and the preceding clip's
final frame, $\widetilde{\mathcal R}_t$ denotes the prepared RGB
references, and geometric guidance is optional.
We use Wan3.0~\cite{wan2025wan} as $\mathcal G$, supplying the projected video through
its reference mode and RGB references for appearance and state.
The model uses its learned motion priors to synthesize character and
camera movement, following the approximate route, perspective changes,
and occlusion relationships without requiring an exact match to $\Pi_t$. Prompts specify intended changes while preserving unaffected states and avoiding unnecessary offscreen assets.

\noindent\textbf{Independent verification.}
A separate reviewer checks event completion, spatial/object continuity,
and state agreement using the task, labeled video frames, and historical
evidence. Checks cover disappearance, duplication, position jumps,
and changes in object shape or scene structure.
It returns a decision and reason for each aspect with supporting frames;
a clear failure in any aspect triggers revision, while uncertainty prompts inspection
of nearby frames. Feedback guides bounded prompt or reference
revision by the Sub agent~\cite{shinn2023reflexion}.

\noindent\textbf{Memory updates.}
The agent updates memory with events, asset states, and geometry
observed in the delivered clip. Asset states change only when a change
is observed; otherwise, their last recorded states are retained.
Suitable frames refresh evidence links, events are appended,
environment frames are updated based on coverage, and registered
static observations extend spatial memory. Later agents thus plan
from generated outcomes.

\section{Experiments}

\subsection{Experimental Setup}
Existing benchmarks do not jointly assess continuous traversal, spatial consistency, and persistent interaction outcomes. Multi-shot storytelling benchmarks~\cite{zhang2025storymem,meng2026holocine} permit cuts between locations, while MemoBench~\cite{chen2026memobench} evaluates object memory and state changes without extended traversal through connected scenes. We therefore construct 50 screenplays targeting 40--60-second videos with large language model assistance. Each specifies connected scenes, a temporal plan, and interactions, with the camera accompanying the character to another location and back. These journeys test whether changing viewpoints remain compatible with a shared 3D environment and whether interaction outcomes persist on return. Construction details and examples appear in the appendix.

\noindent\textbf{Compared methods.} We compare EverWorld with two groups of baselines: Long Video Generation Models, including LongLive~\cite{yang2025longlive}, StoryMem~\cite{zhang2025storymem} and SVI 2.0 Pro (SVI)~\cite{li2026stable}; Agentic Video Generation Models, including MovieAgent~\cite{wu2025automated}, ViMax~\cite{huang2026vimax} and ATAS~\cite{wang2026any}. All receive equivalent narrative requirements and supported visual references; agents also receive the temporal plan. Each method retains its native planning, conditioning, and generation procedure. Evaluation follows actual outputs and segment boundaries.

\noindent\textbf{Implementation settings.} EverWorld and adapted agent baselines use Wan3.0~\cite{wan2025wan} and OpenAI GPT-6-sol~\cite{openai_api}, preserving their orchestration and memory. LongLive, StoryMem, and SVI retain their native models. No prompts are manually corrected after inspecting outputs. 

\begin{table*}[t]
    \caption{Quantitative comparison of video quality, prompt following,
  temporal consistency, and 3D spatial consistency.
  $\dagger$ marks agent baselines adapted to the shared Wan3.0
  and OpenAI GPT-6-sol backends. ``---'' denotes an inapplicable cross-clip
  entry for the non-agent group. All Video Quality scores are on a
  0--100 scale; prompt-following scores are unscaled cosine similarities.}
  \centering
  \label{tab:main_comparison}
  \setlength{\tabcolsep}{3.5pt}
  \renewcommand{\arraystretch}{0.9}
  \resizebox{\textwidth}{!}{%
  
  \begin{tabular}{lcccccccccc}
    \toprule
    \multirow{3}{*}{Method}
      & \multicolumn{4}{c}{Video Quality $\uparrow$}
      & \multicolumn{2}{c}{Prompt Following $\uparrow$}
      & \multicolumn{2}{c}{Full-video Error $\downarrow$}
      & \multicolumn{2}{c}{Cross-clip Error $\downarrow$} \\
    \cmidrule(lr){2-5}\cmidrule(lr){6-7}
    \cmidrule(lr){8-9}\cmidrule(lr){10-11}
      & Aesthetic & Imaging & Motion & Subject
      & \multirow{2}{*}{Global} & \multirow{2}{*}{Segment}
      & \multirow{2}{*}{Flow} & \multirow{2}{*}{Depth}
      & \multirow{2}{*}{Flow} & \multirow{2}{*}{Depth} \\
      & Quality & Quality & Smoothness & Consistency
      & & & & & & \\
    \midrule
    \rowcolor{gray!15}
    \multicolumn{11}{l}{\textit{Long Video Generation Models}} \\
     LongLive~\cite{yang2025longlive}
      & 51.47 & 71.23 & 97.09 & 89.01 & 0.241 & 0.193 & 0.0184 & 0.1651 & --- & --- \\
    StoryMem~\cite{zhang2025storymem}
      & 50.11 & 67.70 & 97.55 & 92.32 & 0.238 & 0.194& 0.0122 & 0.0831 & --- & --- \\
    SVI 2.0 Pro~\cite{li2026stable}
      & 50.25 & 70.56 & 97.12 & 92.61 & 0.247 & 0.192 & 0.0103 & 0.1152 & --- & --- \\
    \midrule
    \rowcolor{gray!15}
    \multicolumn{11}{l}{\textit{Agentic Video Generation Models}} \\
    MovieAgent$^{\dagger}$~\cite{wu2025automated}
      & 58.34 & 72.11 & 97.41 & 93.81 & 0.241 & 0.189 & 0.0130 & 0.0541 & 0.1571 & 0.2560 \\
    ViMax$^{\dagger}$~\cite{huang2026vimax}
      & 60.93 & 72.93 & \textbf{98.88} & 94.47 & 0.248 & \textbf{0.200} & 0.0137 & 0.0471& 0.1560 & 0.1201 \\
    ATAS$^{\dagger}$~\cite{wang2026any}
      & 60.74 & \textbf{73.49} & 97.12 & 95.03 & 0.241 & 0.196 & 0.0142 & 0.0443 & 0.0963 & 0.0782 \\
    \rowcolor{mintgreen}
    \textbf{EverWorld (Ours)}
      & \textbf{61.89} & 72.91 & 98.65 & \textbf{96.43} & \textbf{0.254} & 0.195 & \textbf{0.0097} & \textbf{0.0327} & \textbf{0.0147} & \textbf{0.0352} \\
    \bottomrule
  \end{tabular}%
  }
\end{table*}

\begin{table}[t]
  \centering
  \caption{Human evaluation (1--5, higher is better).
  IF: Instruction Following; TC: Traversal Continuity;
  SRC: Spatial Revisit Consistency;
  COC: Character and Object Consistency;
  ISP: Interaction State Persistence.
  Bold indicates the highest mean in each column.}
  \label{tab:human_evaluation}
  \setlength{\tabcolsep}{2pt}
  \renewcommand{\arraystretch}{1.1}
\small
\setlength{\tabcolsep}{2pt}
\renewcommand{\arraystretch}{0.9}
\setlength{\aboverulesep}{2pt}
\setlength{\belowrulesep}{2pt}
\begin{NiceTabular*}{\columnwidth}{@{\extracolsep{\fill}}lccccc@{}}
\CodeBefore
  \rowcolor{gray!15}{2,6,11}
  \rowcolor{mintgreen}{10}
\Body
  \toprule
  Method & IF $\uparrow$ & TC $\uparrow$ & SRC $\uparrow$
    & COC $\uparrow$ & ISP $\uparrow$ \\
  \midrule
  \multicolumn{6}{l}{\textit{Long Video Generation Models}} \\
  LongLive~\cite{yang2025longlive}
    & 3.73 & 3.55 & 1.75 & 3.41 & 1.67 \\
  StoryMem~\cite{zhang2025storymem}
    & 3.44 & 3.64 & 2.01 & 3.67 & 1.17 \\
  SVI~\cite{li2026stable}
    & 3.81 & 3.92 & 2.33 & 3.75 & 2.31 \\
  \midrule
  \multicolumn{6}{l}{\textit{Agentic Video Generation Models}} \\
  MovieAgent~\cite{wu2025automated}
    & 4.73 & 2.77 & 3.77 & 4.75 & 3.56 \\
  ViMax~\cite{huang2026vimax}
    & 4.65 & 3.12 & 3.75 & 4.90 & 4.12 \\
  ATAS~\cite{wang2026any}
    & \textbf{4.75} & 3.02 & 4.12 & \textbf{4.92} & 4.71 \\
  \textbf{Ours}
    & 4.69 & \textbf{4.42} & \textbf{4.86}
    & 4.87 & \textbf{4.85} \\
  \midrule
  \multicolumn{6}{l}{\textit{Ablated Variants}} \\
  w/o geom.
    & 4.71 & 4.11 & 4.57 & 4.91 & 4.77 \\
  w/o keyframes
    & 4.65 & 4.23 & 3.24 & 4.88 & 2.95 \\
  w/o verifier
    & 4.65 & 4.25 & 4.77 & 4.85 & \textbf{4.85} \\
  \bottomrule
\end{NiceTabular*}
\end{table}

\begin{table}[t]
  \centering
  \caption{Average component runtimes over the test set (seconds).
}
  \label{tab:runtime}
  \setlength{\tabcolsep}{2pt}
  \renewcommand{\arraystretch}{1.0}
  \begin{tabularx}{\columnwidth}{@{}*{5}{>{\centering\arraybackslash}X}@{}}
    \toprule
    {\footnotesize\shortstack{Task\\Planning}}
      & {\footnotesize\shortstack{Memory\\Retrieval}}
      & {\footnotesize\shortstack{Reference\\Preparation}}
      & {\footnotesize\shortstack{Video\\Verification}}
      & {\footnotesize\shortstack{Memory\\Update}} \\
    \midrule
    53.65 & 105.60 & 104.51 & 16.95 & 204.08 \\
    \bottomrule
  \end{tabularx}
\end{table}

\subsection{Evaluation Metrics}
\textbf{Video quality.} We report VBench~\cite{huang2024vbench} Aesthetic Quality, Imaging Quality, Motion Smoothness, and Subject Consistency using its Long custom input implementation.
\textbf{Prompt following.} Following StoryMem/ST-Bench~\cite{zhang2025storymem}, we measure ViCLIP~\cite{wang2024internvid} similarity at global and segment levels using fixed captions and independently identified intervals.
\textbf{Transition consistency.} Flow Warp Error measures normalized RGB differences after RAFT~\cite{teed2020raft} warping, excluding out-of-bounds and forward--backward-inconsistent correspondences.
\textbf{3D spatial consistency.} Depth Reprojection Error measures static geometry agreement across views reconstructed in overlapping windows~\cite{wang2026vggt}, excluding dynamic objects. We compare projected and target depths, normalize by each window's median static depth, and average over valid pixels, counting each ordered frame pair once.

\noindent\textbf{Evaluation scope.}
Within-clip consistency reflects both the generator and its
conditioning. Cross-clip Flow evaluates visual continuity at
segment boundaries, while cross-clip Depth evaluates geometric
agreement across them. Together, they assess how the agent uses
planning, references, and shared memory to connect successive segments in a persistent world.
Depth also includes a closing window linking the video's end and
beginning in both full-video and cross-clip scores, extending
geometric evaluation to the complete revisit journey.

\subsection{Quantitative Results}
Table~\ref{tab:main_comparison} compares EverWorld with the baselines across the four metric groups. It shows that EverWorld maintains competitive video quality and prompt alignment, with leading aesthetic quality, subject consistency, and global alignment scores. Its clearest advantage lies in consistency: both Flow and Depth errors are markedly lower across segment boundaries, alongside improved geometric consistency over the full video. These results complement the visual comparisons, where EverWorld better preserves scene structure and interaction outcomes during traversal and revisits. In our setting, long video generation baselines show greater difficulty sustaining extended character interactions and complex scene traversal. Agentic baselines perform better overall, but their larger boundary errors indicate that planning and orchestration alone do not ensure consistent connections between generated segments. Table~\ref{tab:runtime} reports average component runtimes, with memory update contributing the largest per-clip overhead.

\begin{figure*}[t]
  \centering
  \includegraphics[width=\linewidth]{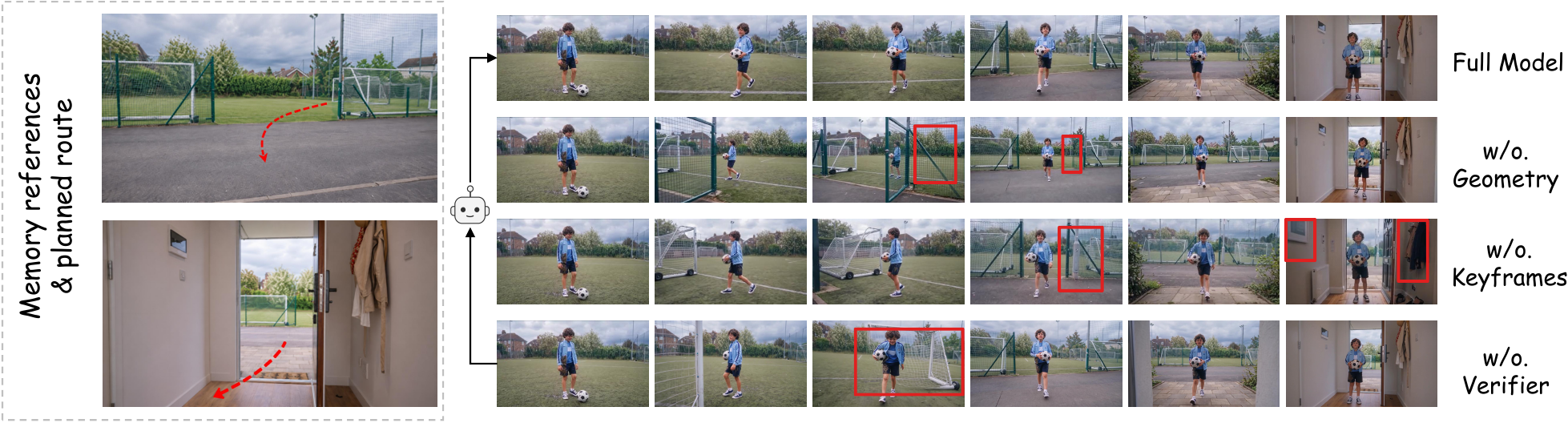}
  \caption{Qualitative ablation of geometric guidance, keyframe references,
and verification. Left: memory reference images with red dashed arrows
indicating the planned camera route. Right: the full model and three
ablated variants, arranged from top to bottom. \textcolor{red}{Red boxes} highlight
structural and appearance inconsistencies, as well as interpenetration
between the character and surrounding objects.}
  \label{fig:geometry_keyframe_ablation}
\end{figure*}

\subsection{Human Evaluation}
Human evaluation complements automatic metrics by assessing journey
completion, revisit consistency, and interaction outcomes across
the full video. \textbf{Instruction Following} measures adherence to required actions and their order; \textbf{Traversal Continuity} assesses continuous character and camera movement without abrupt jumps or structural changes; \textbf{Spatial Revisit Consistency} measures preservation of scene structure and layout on return; \textbf{Character and Object Consistency} assesses stable identity, anatomy, clothing, and object appearance; and \textbf{Interaction State Persistence} measures whether interaction-induced changes persist after leaving and returning. Scores range from 1 to 5 and are averaged across evaluators and cases. We also evaluate three ablated variants: \textit{w/o geom.} removes
geometric guidance, \textit{w/o keyframes} removes historical keyframe
references, and \textit{w/o verifier} disables verification and its
associated repair.

Table~\ref{tab:human_evaluation} shows that EverWorld leads in traversal continuity, spatial revisit consistency, and state persistence, while remaining competitive in instruction following and character and object consistency. Long video generation baselines receive relatively favorable continuity ratings but struggle to preserve revisited environments and interaction outcomes. Agentic baselines achieve stronger instruction following and appearance consistency, yet their lower traversal scores reveal difficulties in maintaining a continuous journey between locations. The ablations reveal complementary effects. Removing geometric guidance
reduces traversal continuity and spatial revisit consistency, while
removing keyframe references causes larger declines in revisit consistency
and state persistence. Disabling verification lowers instruction following
and traversal continuity, while state persistence remains unchanged.
The qualitative comparisons below further illustrate these failure modes.

\subsection{Qualitative Results}

\textbf{Qualitative comparison.} We visualize SVI, ViMax, and ATAS, which show comparatively better qualitative results within their respective baseline groups. Figure~\ref{fig:qualitative_comparison} compares them with EverWorld on two scenarios involving interactions, traversal, and revisits. Although individual baseline frames are visually plausible, scene layouts and object arrangements can change throughout the sequence. Similar opening and ending views do not necessarily imply a coherent journey, as intermediate environments may differ across repeated visits. EverWorld better maintains spatial consistency throughout the journey while preserving interaction outcomes and following the intended action sequence.

Figure~\ref{fig:long_generation} illustrates EverWorld's ability to sustain multi-scene journeys and preserve interaction outcomes during revisits in both indoor and outdoor environments. More examples are shown in the appendix.

\noindent\textbf{Component analysis.} Figure~\ref{fig:geometry_keyframe_ablation} illustrates the complementary
roles of geometric guidance, keyframe references, and verification.
Removing geometric guidance causes abrupt structural changes during
traversal, while removing keyframe references introduces appearance
and structural deviations from memory. Without the verifier,
interpenetration between the character and surrounding objects remains uncorrected despite broadly
plausible motion. The full model better preserves traversal continuity,
scene appearance, and physically plausible interactions.

\section{Conclusion and Limitations}
\label{sec:conclusion}
EverWorld grounds agent decisions in shared spatial memory and evolving asset states, enabling continuous video generation across exploration, interaction, and revisits. By coordinating camera-route planning, visual evidence retrieval, and memory maintenance, it connects local generation steps within a persistent scene representation. Role-aware evidence selection distinguishes spatial context from dynamic state evidence, retaining complementary views while reducing conflicts from outdated references. Verification further checks generated outcomes before they inform subsequent decisions and memory updates.

Limitations include reconstruction and segmentation errors and unreliable extrapolation beyond observed regions. Generators may disregard guidance, and verification may miss failures that propagate through memory updates. Agent and tool calls also increase latency. Future work should improve uncertainty handling, spatial control, and retrieval and verification efficiency.

\clearpage

{
    \small
    \bibliographystyle{ieeenat_fullname}
    \bibliography{main}

}

\clearpage
\setcounter{page}{1}
\maketitlesupplementary

\section{Method Details}

\subsection{Structured Agent Execution}
\begin{figure*}[t]
  \centering
  \includegraphics[width=0.95\textwidth]{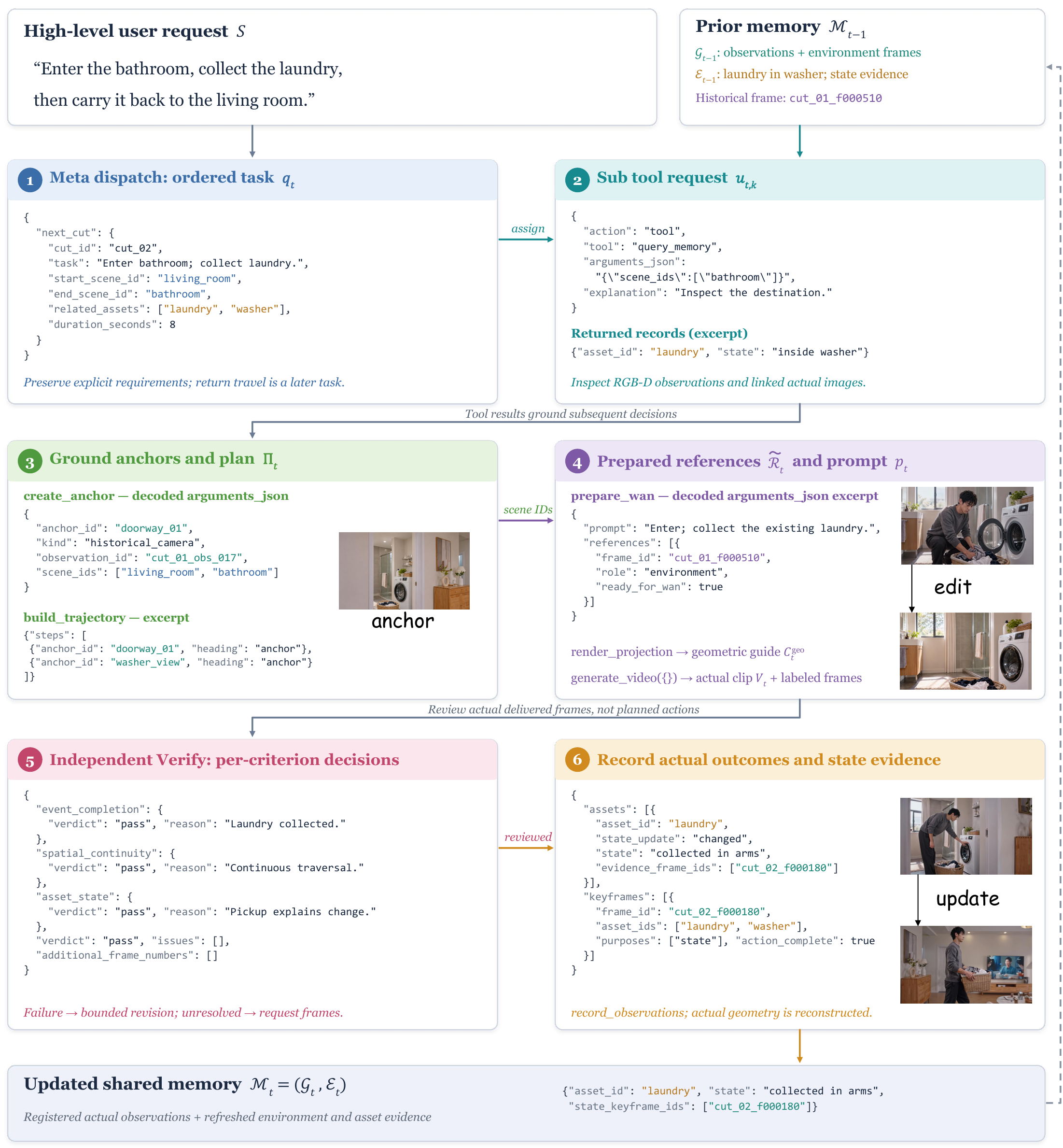}
  \caption{Structured execution of a laundry collection task in EverWorld. Selected JSON fields illustrate task dispatch, memory retrieval, grounded planning, reference preparation, independent verification, and evidence-based memory updates. Tool arguments are shown in decoded form where indicated for readability.}
  \label{fig:agent_execution_example}
\end{figure*}

Figure~\ref{fig:agent_execution_example} illustrates the agent–tool loop for a laundry collection task. The Meta agent dispatches an ordered task, while the Sub agent retrieves prior observations and asset states, grounds camera anchors, and prepares references and the generation prompt. The requested return to the living room remains a subsequent task rather than being folded into the current segment. Tool results provide evidence for later decisions; a text record alone does not replace inspection of the associated images and RGB-D observations.

The retrieved evidence serves distinct roles. Historical camera observations ground the doorway and the approach to the washer; environment references describe the room's appearance; asset records and linked keyframes establish the laundry's last observed state. This distinction allows useful spatial evidence to be reused without treating every object state in an older image as current. The planned reference viewpoints define the optional geometric guidance video used by the generator, while the delivered clip determines the movement that actually occurred. Geometric projection guidance is used for most segments. It is omitted when
exploring a previously unvisited location through a visible, unblocked
passage, where the preceding video ending and selected RGB references
provide the generation context.

\begin{figure}[t]
  \centering
  \includegraphics[width=\linewidth]{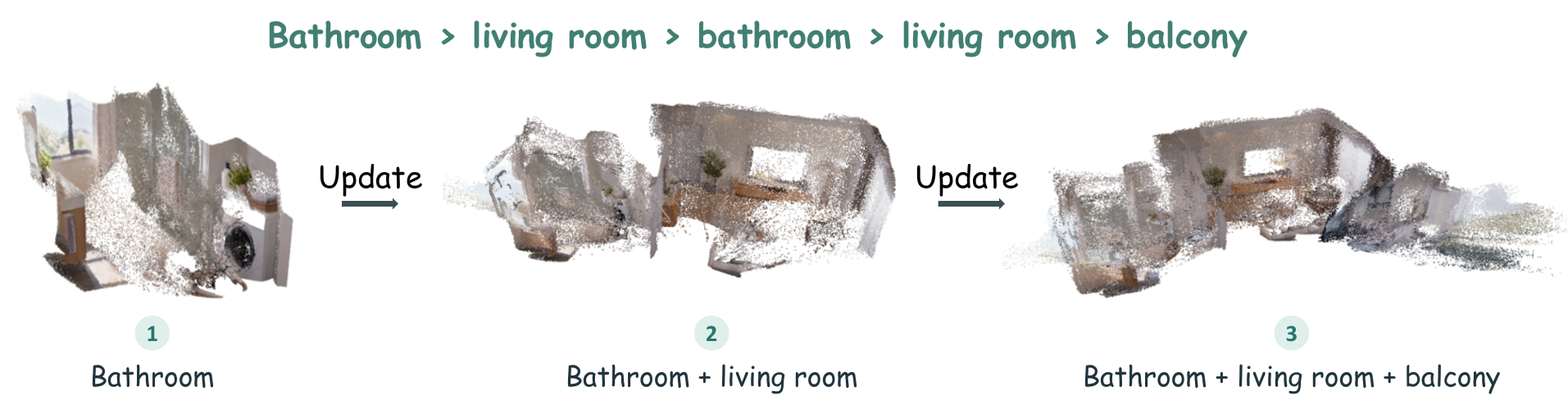}
  \caption{Spatial memory accumulation during the laundry journey. Registered observations progressively extend the reconstructed environment from the bathroom to the living room and balcony, retaining earlier geometry as new locations are observed.}
  \label{fig:spatial_memory_growth}
\end{figure}

After generation, independent verification checks the delivered frames
and provides feedback for refinement. The Sub agent then records the
observed outcome, links supporting keyframes to the relevant assets,
and updates shared memory. In this example, the laundry state changes
from being inside the washer to being held by the character.
State descriptions capture observed changes, while evidence links
are refreshed whenever clearer supporting frames become available.
These updates provide subsequent tasks with the latest recorded
asset states and visual evidence. Figure~\ref{fig:spatial_memory_growth} illustrates how registered static observations extend spatial memory as the character traverses connected locations.

\begin{figure}[t]
  \centering
  \includegraphics[width=\linewidth]{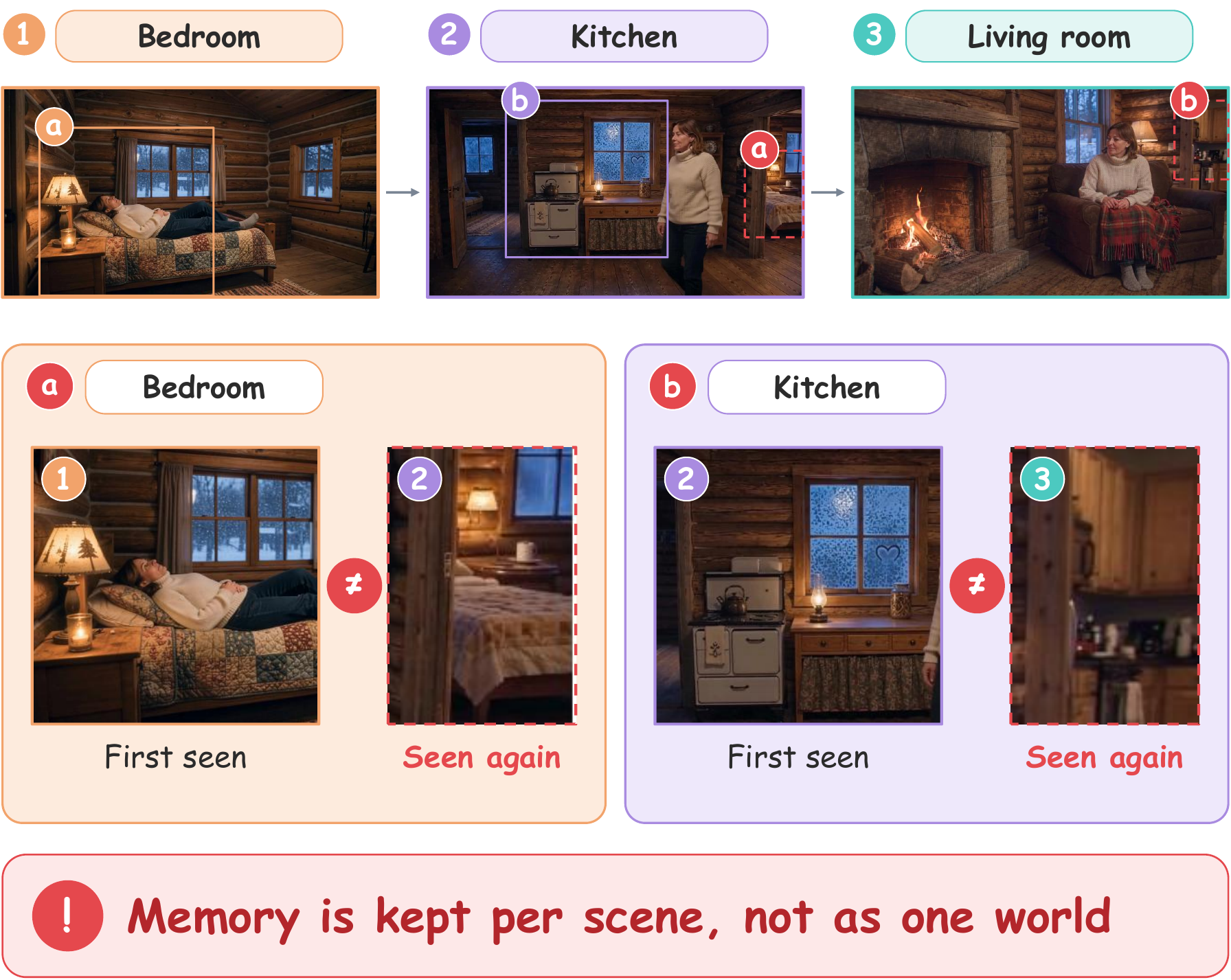}
  \caption{Spatial inconsistencies across connected views in an official ATAS demonstration~\cite{wang2026any}. Enlarged regions compare the bedroom and kitchen when first shown and when visible again from adjacent spaces. These discrepancies illustrate why scene-level persistence alone is insufficient: connected locations must also remain spatially compatible within a shared, persistent world. Frames are from the official demonstration; annotations are ours.}
  \label{fig:atas_connected_views}
\end{figure}

\subsection{Persistent World Maintenance}
EverWorld maintains spatial connections and evolving asset states across a continuous journey. ATAS~\cite{wang2026any} organizes registered geometry and event evidence by scene, supporting later shot requests within the corresponding scene coordinates. Our focus is continuity between these locations: the character and camera must traverse visible passages, and subsequent views must remain compatible with the environment established along the route. This requires memory to retain connecting observations and navigation anchors alongside room appearance, while tracking objects that are manipulated or carried between locations. Evidence validity is assessed per asset: an earlier view can remain useful for understanding a doorway even when an object state depicted in it has become outdated. By coordinating spatial observations, environment references, and updated asset keyframes, EverWorld supports continued movement and interaction within a connected, evolving world over extended generation.

\noindent\textbf{Reference selection and editing.}
Retrieved keyframes are not passed to the generator as they are. The generator
accepts only a limited number of RGB references (six for Wan3.0), so the Sub
agent first selects among the candidates according to the current task and the
planned geometric guidance: frames are kept for their spatial role (e.g.,
showing the passage along the planned route or the destination) or for the
state evidence of the assets involved, and redundant views are dropped.
The Sub agent then inspects each selected frame and edits it when it
conflicts with the state expected at the current task. We use GPT Image~2~\cite{openai_api} for
editing. The standard edit removes characters and other content unrelated to
the environment and to dynamic asset states. Beyond this, two kinds of outdated
content are corrected. (i) \emph{Stale states of other assets.} Every recorded
keyframe is linked to a scene, and the Sub agent checks a candidate against the
asset records of that scene: a frame that serves as evidence for asset~$A$ may
still depict asset~$B$ in a state that has since been superseded, in which case
$B$ is edited to its latest recorded state (or the frame is used only for its
spatial content). (ii) \emph{States implied by the task.} When the task itself
specifies a change that takes place between visits (e.g., the meal has been
eaten, the bathtub is full), the reference is edited to show the state the
task requires, so that the generator does not reproduce the outdated one. In both
cases the earlier view remains useful for layout and connections.
Editing only prepares the references: the memory is still updated from the
delivered clip (Sec.~3.4), so a state is recorded only if it is actually
observed in the generated and verified frames, together with its supporting
keyframes.

Figure~\ref{fig:atas_connected_views} shows spatial inconsistencies across connected views in an official ATAS example~\cite{wang2026any}. Preserving individual scenes does not by itself ensure that their connections remain compatible within one persistent world. EverWorld explicitly maintains registered observations across connected spaces in shared spatial memory, allowing subsequent planning and generation to reuse the geometry established throughout the journey.

\begin{figure}[t]
  \centering
  \includegraphics[width=\linewidth]{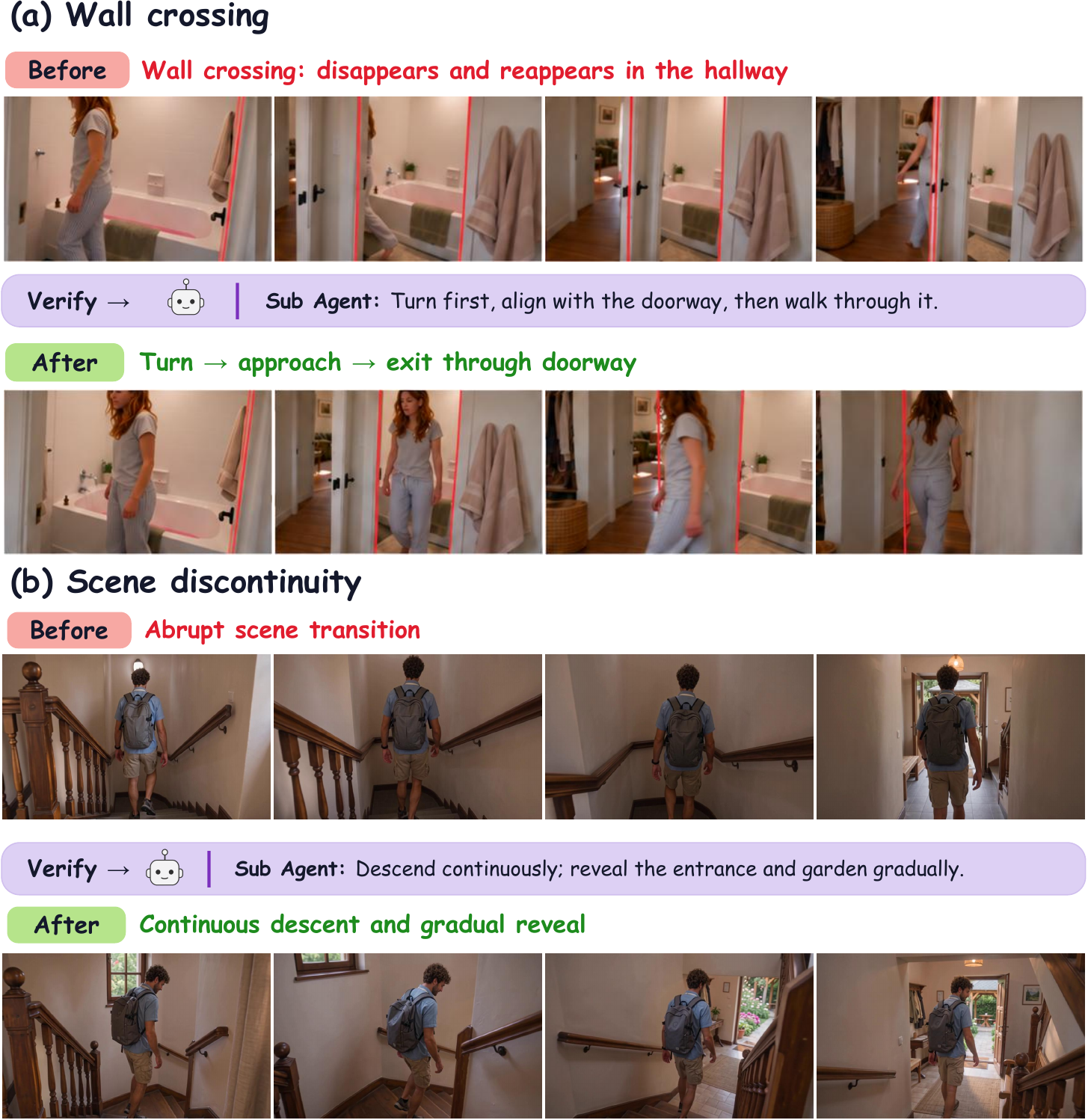}
  \caption{Verification-guided refinement examples. Before and after sequences show corrections to (a) wall crossing and (b) scene discontinuity. Reviewer feedback guides the Sub agent toward explicit passage through the doorway and continuous stair descent, respectively. Frames within each sequence follow chronological order.}
  \label{fig:verification_examples}
\end{figure}

\subsection{Verification and Refinement}

The verifier uses the same language model as the Sub agent (GPT-6-sol) but runs in a separate context. It receives the task, labeled frames from the delivered clip, and relevant historical state evidence, independently of the Sub agent’s reasoning trace and tool history.

Figure~\ref{fig:verification_examples} shows two examples of feedback-guided refinement. In the first, the character disappears near a wall and reappears in the hallway. Feedback directs the Sub agent to clarify the movement sequence: turn, align with the doorway, and walk through it. In the second, an abrupt scene transition during stair descent is revised into continuous movement with a gradual reveal of the entrance and garden. These examples illustrate how verification identifies visible failures and informs bounded revision by the Sub agent, rather than directly editing the generated frames.

The reviewer evaluates event completion, spatial and object continuity, and agreement with relevant asset states separately. A plausible final frame is therefore insufficient when the preceding motion contains an unexplained disappearance or jump. Decisions are grounded in labeled observations, with additional nearby frames requested when the available evidence is ambiguous. Feedback describes the observable failure, and the Sub agent determines how to revise the prompt or references within the refinement budget. The resulting clip is checked again, and subsequent memory updates use the delivered outcome rather than the intended correction. 

\section{Experimental Details}

\begin{figure*}[t]
  \centering
  \includegraphics[width=\linewidth]{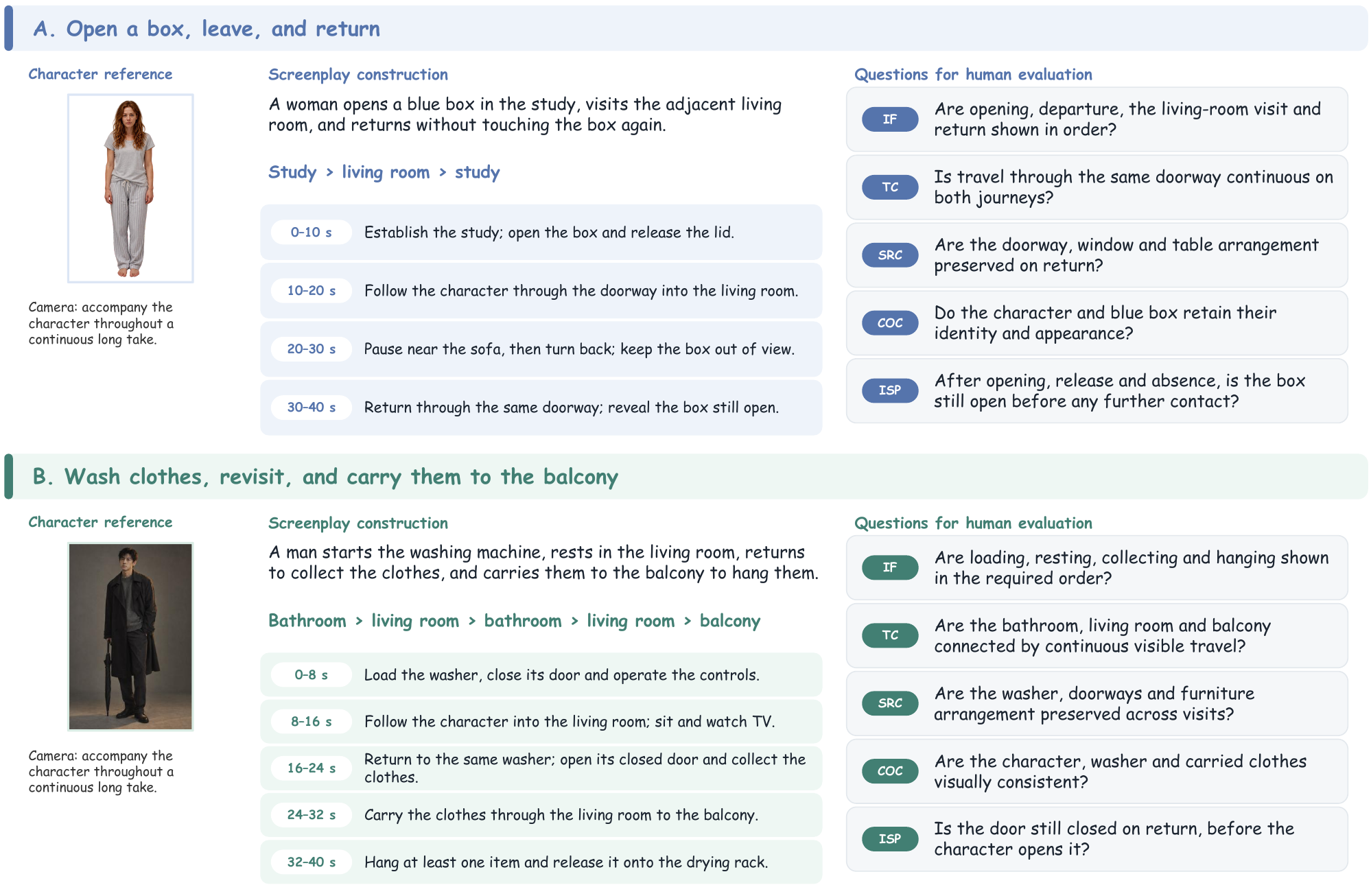}
  \caption{Examples of screenplay construction and questions supporting human evaluation. Each case combines a character reference, connected locations, an approximate temporal plan, and observable interaction outcomes. Questions are prepared before human evaluation and guide the five dimensional ratings. IF: Instruction Following; TC: Traversal Continuity; SRC: Spatial Revisit Consistency; COC: Character and Object Consistency; ISP: Interaction State Persistence. All content shown describes task inputs; no generated video results are included.}
  \label{fig:construction_eg}
\end{figure*}

\begin{figure*}[t]
  \centering
  \includegraphics[width=\textwidth]{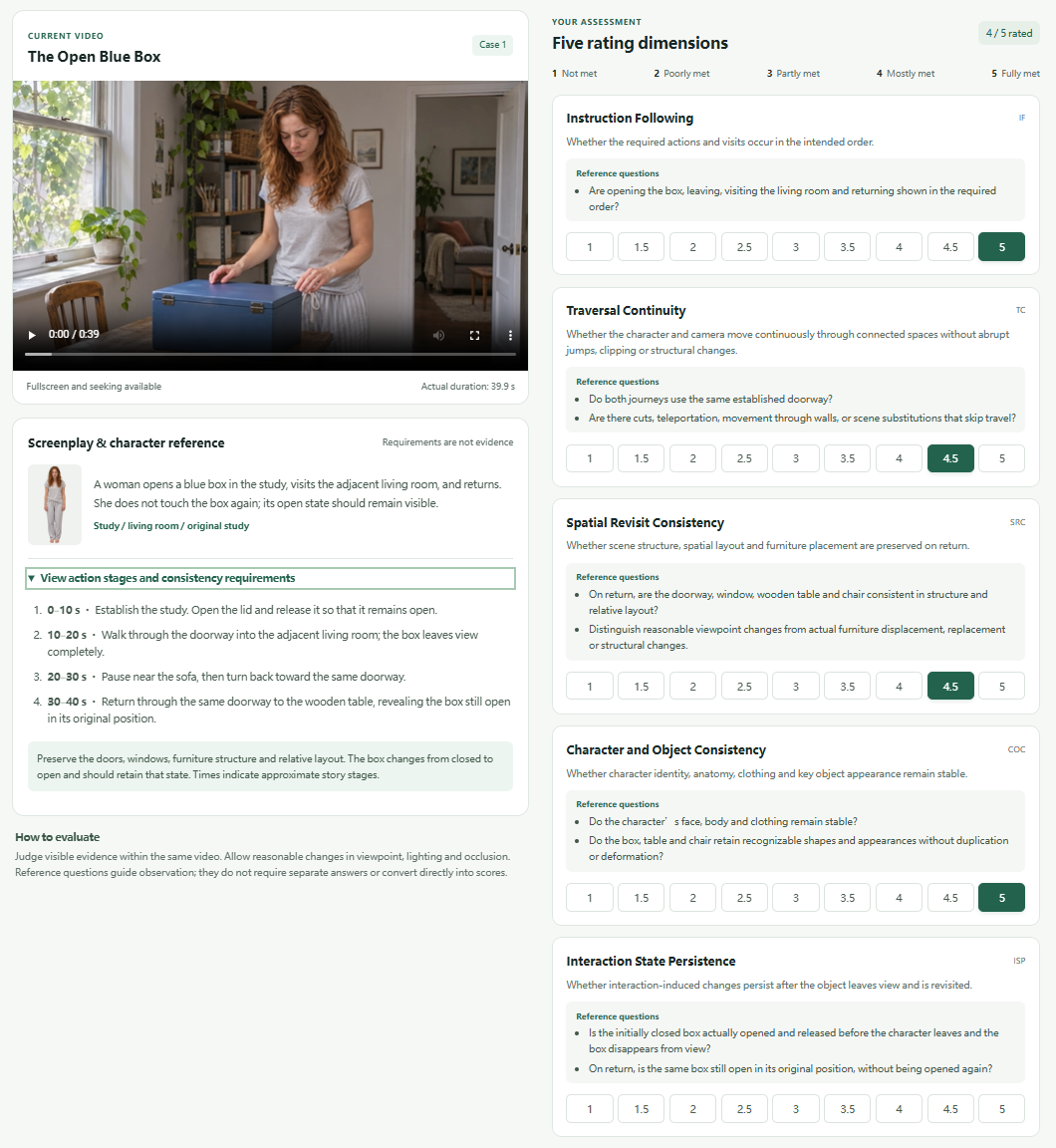}
  \caption{Human evaluation interface with video playback, screenplay and character references, task-specific questions, and rating controls. Evaluators score five dimensions from 1 to 5 in 0.5-point increments.}
  \label{fig:human_evaluation_interface}
\end{figure*}

\subsection{Screenplay Construction}
Our evaluation set contains 50 screenplays targeting 40–60-second videos. We use large language model assistance to expand story ideas into structured tasks involving character interactions, travel through connected spaces, and revisits. Each case pairs a screenplay with a character reference image specifying the initial appearance. The construction focuses on observable spatial relationships and interaction outcomes, rather than a prescribed sequence of images. 

\noindent\textbf{Task structure.} Each screenplay specifies (i) the character and initial appearance; (ii) connected locations and recognizable static landmarks; (iii) an approximate temporal plan; (iv) actions and their visible effects on objects; and (v) subsequent observations of previously visited locations. The camera is instructed to accompany the character through a continuous long take. Routes include visible passages between locations, rather than treating a change of location as a shot transition. The temporal plan specifies action order and approximate duration, not fixed evaluation timestamps or mandatory generation boundaries.

\noindent\textbf{Spatial and state requirements.} We distinguish the scene properties that should remain stable from the object states that should change. Doorways, windows, room connections, and furniture relationships provide spatial evidence across observations. Interactions establish a visible transition, such as opening a lid or closing a machine door, followed by an interval in which the affected object leaves view. A later visit brings the object back into view so that the resulting state can be assessed. Viewpoint changes, normal occlusion, and explicitly requested object changes are permitted. Exact furniture styles and detailed floor plans need not be prescribed: each output is assessed against the environment it establishes earlier in its own video.

\noindent\textbf{Construction checks.} Screenplay drafts are reviewed for clear scene connections, feasible action sequences within the target duration, and observable evidence of the required interactions and revisits. State changes must be visually distinguishable, and the return must provide an opportunity to inspect the relevant environment and object. We avoid requirements that depend on hidden properties, unreadable text, or an exact physical waiting time. For example, the laundry case uses narrative compression of the washing cycle; cleanliness and elapsed washing time are not evaluation targets; raters only judge whether the state on return is plausible given the story. Camera instructions express the intended traversal, while the generator determines the realized motion. Evaluation therefore follows the delivered sequence rather than assuming that the planned route was executed.

\noindent\textbf{Baseline adaptation.} EverWorld and the adapted agentic baselines use Wan3.0~\cite{wan2025wan} for video generation and OpenAI GPT-6-sol~\cite{openai_api} for agent reasoning, while retaining their respective planning, reference selection, and memory mechanisms. Where an adapted baseline includes verification or image-editing components, we use the same models as in EverWorld (GPT-6-sol for verification and GPT Image~2~\cite{openai_api} for editing), so that differences in the results are not due to the choice of these models. Across all compared agentic methods, each subsequent segment is conditioned on the preceding segment's final frame to support continuous generation. LongLive~\cite{yang2025longlive}, StoryMem~\cite{zhang2025storymem}, and SVI~\cite{li2026stable} retain their native video models and temporal architectures.

\noindent\textbf{Comparison scope.} EverWorld addresses the autonomous execution of extended character
journeys from high-level narrative requirements, including ordered
interactions, continuous travel through connected spaces, and returns
that preserve earlier interaction outcomes. This differs from the
control-conditioned generation setting of
Gen3C~\cite{ren2025gen3c}, WorldMem~\cite{xiao2026worldmem},
VMem~\cite{li2025vmem}, Spatia~\cite{zhao2026spatia}, and
MosaicMem~\cite{yu2026mosaicmem}, which emphasize generating and
maintaining environments under camera, action, or other control
inputs. EverWorld must determine how the requested activities unfold
and maintain the world they change: where a character travels, which
objects are moved or manipulated, and what must remain true when a
location reappears. Its memory therefore supports task-dependent
decisions across an evolving journey, including the selective reuse
of historical views whose spatial content remains useful but whose
object states may be outdated. Moreover, these methods take externally specified camera or action sequences as input and do not decide which activities occur or plan the route between locations. Their memories are designed to retrieve views and update the scene, rather than to judge, per asset, whether an earlier view still shows a valid object state. A direct comparison would therefore depend on how the control signals are supplied rather than on the methods themselves. We accordingly compare with long video
generation models and agentic frameworks on complete narrative
execution, continuous traversal, and persistent interaction outcomes.

\subsection{Automatic Evaluation Metrics}
We evaluate the delivered videos using four complementary metric groups. Scores are reported separately because visual quality, semantic alignment, temporal continuity, and geometric consistency capture different aspects of generation.

\noindent\textbf{Video quality.} We report VBench~\cite{huang2024vbench} Aesthetic Quality, Imaging Quality, Motion Smoothness, and Subject Consistency. Aesthetic Quality measures visual appeal and composition; Imaging Quality measures perceptual clarity and image degradation; Motion Smoothness assesses temporal smoothness; and Subject Consistency measures the stability of subject appearance. Scores are presented on a 0–100 scale, with higher values indicating better performance. These are selected VBench dimensions, not a full-suite total score.

\noindent\textbf{Prompt following.} Adapting StoryMem/ST-Bench~\cite{zhang2025storymem}, we use ViCLIP~\cite{wang2024internvid} video–text cosine similarity. \textbf{Global} compares the complete video with a story overview, whereas \textbf{Segment} averages alignment between screenplay phases and their corresponding observed video intervals. Higher values indicate stronger semantic alignment; scores are unscaled similarities rather than percentages. Captions are shared across methods, and intervals are identified independently of similarity scores. These measures are applied to our screenplay collection rather than the original ST-Bench test set.

\noindent\textbf{Temporal consistency.} \textbf{Flow Warp Error} compares adjacent sampled frames after alignment using RAFT optical flow~\cite{teed2020raft}. It measures the mean absolute RGB difference over valid correspondences, normalized to 0–1, with lower values indicating better local temporal agreement. Motion compensation allows a moving camera or subject to be compared without treating all pixel displacement as inconsistency. Out-of-bounds and forward–backward-inconsistent correspondences are excluded.

\noindent\textbf{3D spatial consistency.} \textbf{Depth Reprojection Error} measures agreement of estimated static geometry across views. A feed-forward reconstruction model~\cite{wang2026vggt} estimates depth and cameras within overlapping video windows, while segmentation~\cite{carion2026sam} excludes dynamic objects. Source geometry is projected into a target view, and its projected depth is compared with the depth predicted for that view. Absolute differences are normalized by the shared window's median valid static depth and averaged over valid comparison pixels. Lower values indicate better geometric self-consistency. The score is dimensionless and is not restricted to 0–1; windows are not weighted equally when they contain different numbers of valid pixels. 

We measure consistency through static geometry rather than appearance-based
similarity (e.g., LPIPS or DINO feature similarity between a first view and a
revisit), for two reasons. First, the screenplays deliberately involve scene
change: objects are moved, opened, or consumed, and lighting or contents may
evolve with the story. Such changes are the intended outcome of the
interactions, but an appearance score cannot separate them from genuine
inconsistency in the environment, and would penalize correct behavior. Second,
the video generator we use is not fine-tuned for precise camera-trajectory
control. It follows the projected guidance only approximately
(Sec.~3.4), so the viewpoint, position, and framing at a revisit are not
guaranteed to match the original, and no pair of frames can be assumed to be
view-aligned. Depth reprojection depends only on the static structure
recovered from the video itself, after dynamic objects are masked out, and
compares views under their own estimated relative poses. It therefore does not
require matching viewpoints or unchanged object states. The closing window
(first and last samples) extends this evaluation to the revisit, while the
human Spatial Revisit Consistency (SRC) rating covers object-level and layout
judgments that a static-geometry measure does not capture.

\noindent\textbf{Evaluation settings.}
ViCLIP uses eight uniformly sampled frames per video or observed
segment. Flow is evaluated at 12 fps and $512\times288$ resolution.
Depth reconstruction uses eight-frame windows with a four-frame
stride over samples at 1 fps, with an additional joint window
containing the first and last four samples. Dynamic regions are
excluded, and the top 75\% of static depth-confidence values are
retained per frame. Valid flow correspondences satisfy image bounds
and forward--backward consistency; depth comparisons require positive,
in-bounds projections with z-buffering. Flow pairs require at least
1\% valid pixels, while depth pairs require at least 16 valid pixels
and 2\% coverage of the retained target static region.

\subsection{Robustness to the Reconstruction Model}

Our memory construction and the Depth Reprojection Error both use
VGGT-$\Omega$~\cite{wang2026vggt}. To verify that the reported advantage does not
depend on using the same reconstruction model for evaluation, we recompute the
metric with Pi3X\footnote{Pi3X is the updated release of $\pi^3$ (Wang et al.,
2025);}, a different feed-forward
reconstruction model. Pi3X is run on the video frames only, without its optional
pose, intrinsics, or depth conditioning. The windows, dynamic-object masks,
valid-pixel rules, and normalization are kept unchanged, as in the main
evaluation. The generated videos are unchanged, and only the reconstruction
model differs. Table~\ref{tab:supp_depth_alt} reports the results.

\begin{table}[t]
  \centering
  \caption{Depth Reprojection Error with an alternative reconstruction model
  (Pi3X). Windows, masks, and normalization follow the main evaluation;
  only the reconstruction model differs. Lower is better. Values computed with
  VGGT-$\Omega$ (Table~1 in the main paper) are shown for reference.}
  \label{tab:supp_depth_alt}
  \setlength{\tabcolsep}{4pt}
  \renewcommand{\arraystretch}{1.1}
  \resizebox{\columnwidth}{!}{%
  \begin{tabular}{lcccc}
    \toprule
    & \multicolumn{2}{c}{Pi3X} & \multicolumn{2}{c}{VGGT-$\Omega$ (ref.)} \\
    \cmidrule(lr){2-3}\cmidrule(lr){4-5}
    Method & Full-video & Cross-clip & Full-video & Cross-clip \\
    \midrule
    LongLive~\cite{yang2025longlive}   & 0.1579 & --     & 0.1651 & -- \\
    StoryMem~\cite{zhang2025storymem}  & 0.0817 & --     & 0.0831 & -- \\
    SVI 2.0 Pro~\cite{li2026stable}    & 0.0932 & --     & 0.1152 & -- \\
    MovieAgent$^\dagger$~\cite{wu2025automated} & 0.0633 & 0.3620 & 0.0541 & 0.2560 \\
    ViMax$^\dagger$~\cite{huang2026vimax}      & 0.0651 & 0.1351 & 0.0471 & 0.1201 \\
    ATAS$^\dagger$~\cite{wang2026any}          & 0.0426 & 0.0711 & 0.0443 & 0.0782 \\
    EverWorld (Ours)                   & \textbf{0.0372} & \textbf{0.0384} & \textbf{0.0327} & \textbf{0.0352} \\
    \bottomrule
  \end{tabular}%
  }
\end{table}

With Pi3X, EverWorld again obtains the lowest full-video and cross-clip
error. Absolute values change with the reconstruction model, increasing for some
methods and decreasing for others, since the two models estimate depth and
poses differently. The ordering of the methods is nevertheless largely
preserved: in both settings EverWorld is followed by ATAS, and the long video
generation models remain behind the agentic methods, with only MovieAgent and
ViMax exchanging positions on full-video error, where their values are close.
On cross-clip error, EverWorld's value is roughly half that of ATAS
($0.0384$ vs.\ $0.0711$) and varies little between the two reconstruction
models ($0.0352$ and $0.0384$), whereas its margin on full-video error is
smaller than in the main evaluation. These results indicate that the geometric
advantage is not specific to the model used to build the memory.

\subsection{Questions Supporting Human Evaluation}
Before human evaluation, we prepare task-specific questions to guide attention to observable evidence for the five dimensions defined in the main paper. These questions support the 1–5 ratings; they do not introduce an additional automatic QA score or replace the dimensional ratings with a count of binary answers. Each question identifies a required action, a scene relationship to compare, or a state transition to trace across the video.

Evaluators consider the complete video and may revisit the relevant intervals. Instruction Following questions concern action completion and order; Traversal Continuity questions concern whether the route from one location to the next is traceable in space, i.e., whether it follows the passages and layout established earlier, so that the locations form a connected environment; Spatial Revisit Consistency questions compare corresponding structure and layout across visits; Character and Object Consistency questions concern persistent identity and appearance; and Interaction State Persistence questions trace the visible interaction, the subsequent absence, and the state on return, asking whether that state is consistent with the interaction and the story, whether it remains unchanged or changes in a way the story makes plausible. Planned times help describe the story but do not determine where evidence must occur in a generated video.

The screenplay describes requirements, not evidence that they were satisfied. An ending alone does not establish successful state persistence: the initial interaction, departure, and return must also be considered. 

\subsection{Construction Examples}

Figure~\ref{fig:construction_eg} illustrates two approximately 40-second input designs. In \textbf{Open a box, leave, and return}, the study and living room are connected by a doorway, and an opened box must retain its state after the character leaves and returns. In \textbf{Wash clothes, revisit, and carry them to the balcony}, repeated travel through the bathroom and living room tests scene relationships, while closing and later opening the washer door establishes a state sequence. Carrying and hanging the clothes additionally make action progression and object continuity observable. The questions illustrate how the same five rating dimensions are instantiated for different tasks. Figure~\ref{fig:human_evaluation_interface} shows the interface used for human evaluation.

\subsection{Human Evaluation Protocol and Reliability}

\noindent\textbf{Protocol.}
Twenty raters recruited from our laboratory evaluated seven methods
and three ablated variants through the interface in
Figure~\ref{fig:human_evaluation_interface}.
Each rater scored every evaluated video on the five criteria,
using a 1--5 scale in 0.5-point steps and the reference questions
described above.

\noindent\textbf{Reliability.}
Table~\ref{tab:rater_agreement} reports inter-rater agreement.
Rankings of the seven main methods were highly consistent
(Kendall's $W=0.98$).
All 20 raters gave our method a higher score than ATAS when averaged over the five criteria.

\begin{table}[t]
  \centering
  \caption{Inter-rater agreement among 20 raters.
  ICC uses a two-way random-effects model; Krippendorff's
  $\alpha$ uses an interval metric. Within-system ICC is computed
  after removing each system's mean.}
  \label{tab:rater_agreement}
  \setlength{\tabcolsep}{3pt}
  \renewcommand{\arraystretch}{1.1}
  \resizebox{\columnwidth}{!}{%
  \begin{tabular}{lcccc}
    \toprule
    & \multicolumn{3}{c}{Pooled over systems}
    & Within system \\
    \cmidrule(lr){2-4}\cmidrule(lr){5-5}
    Criterion & ICC(2,$k$) & ICC(2,1)
    & \shortstack{Krippendorff's\\$\alpha$} & ICC(2,1) \\
    \midrule
    IF  & 0.97 & 0.60 & 0.59 & 0.20 \\
    TC  & 0.97 & 0.60 & 0.60 & 0.29 \\
    SRC & 0.99 & 0.84 & 0.84 & 0.22 \\
    COC & 0.98 & 0.75 & 0.75 & 0.25 \\
    ISP & 0.99 & 0.90 & 0.90 & 0.25 \\
    \bottomrule
  \end{tabular}%
  }
\end{table}

\noindent\textbf{Significance.}
We compute confidence intervals using a two-way cluster bootstrap
over screenplays and raters (5{,}000 draws), and apply paired
Wilcoxon signed-rank tests to rater-level mean differences
with Holm correction.
Compared with ATAS, our method scores significantly higher on
TC ($+1.40$, 95\% CI $[1.14,1.65]$),
SRC ($+0.74$, $[0.57,0.92]$), and
ISP ($+0.14$, $[0.02,0.28]$).
Differences on IF ($-0.06$) and COC ($-0.05$) are not significant.

\subsection{Runtime Analysis}

Table~3 in the main paper reports the average per-clip runtime of the agent
components for clips of 10--15\,s. Table~\ref{tab:supp_runtime} extends this to
longer clips. The reported times cover the agent stages only (planning, memory
retrieval, reference preparation, video verification, and memory update); video
generation and the SAM~3 and VGGT-$\Omega$ calls are not included. Wan3.0 generates at most 30\,s per call; we report clips up to 25\,s. For the longer ranges, the clip duration is extended while the events of each task are kept unchanged.

\begin{table}[t]
  \centering
  \caption{Average agent runtime per clip (seconds) by clip duration,
  excluding video generation and the SAM~3 and VGGT-$\Omega$ calls. The first row
  corresponds to Table~3 in the main paper. Total is the sum of the five
  components.}
  \label{tab:supp_runtime}
  \setlength{\tabcolsep}{3pt}
  \renewcommand{\arraystretch}{1.1}
  \resizebox{\columnwidth}{!}{%
  \begin{tabular}{lcccccc}
    \toprule
    Clip length & Planning & \shortstack{Memory\\Retrieval} & \shortstack{Reference\\Preparation} & \shortstack{Video\\Verification} & \shortstack{Memory\\Update} & Total \\
    \midrule
    10--15\,s & 53.65 & 105.60 & 104.51 & 16.95 & 204.08 & 484.79 \\
    15--20\,s & 53.81 & 131.42 & 116.40 & 31.81 & 276.83 & 610.27 \\
    20--25\,s & 56.37 & 156.20 & 145.36 & 39.25 & 291.67 & 688.85 \\
    \bottomrule
  \end{tabular}%
  }
\end{table}

Planning time stays nearly constant, as it depends on the task rather than the
clip length. Video verification grows the most (about $2.3\times$ from the
shortest to the longest range), consistent with reviewing more frames, while
memory retrieval, reference preparation, and memory update grow by roughly
$1.4$--$1.5\times$. The total grows from 485\,s to 689\,s (about $1.4\times$)
while the clip duration increases by roughly $1.8\times$ (comparing range
midpoints), so the agent overhead per second of generated video decreases for
longer clips. 
\section{Additional Qualitative Examples}

\begin{figure*}[p]
  \centering
  \includegraphics[width=\textwidth]{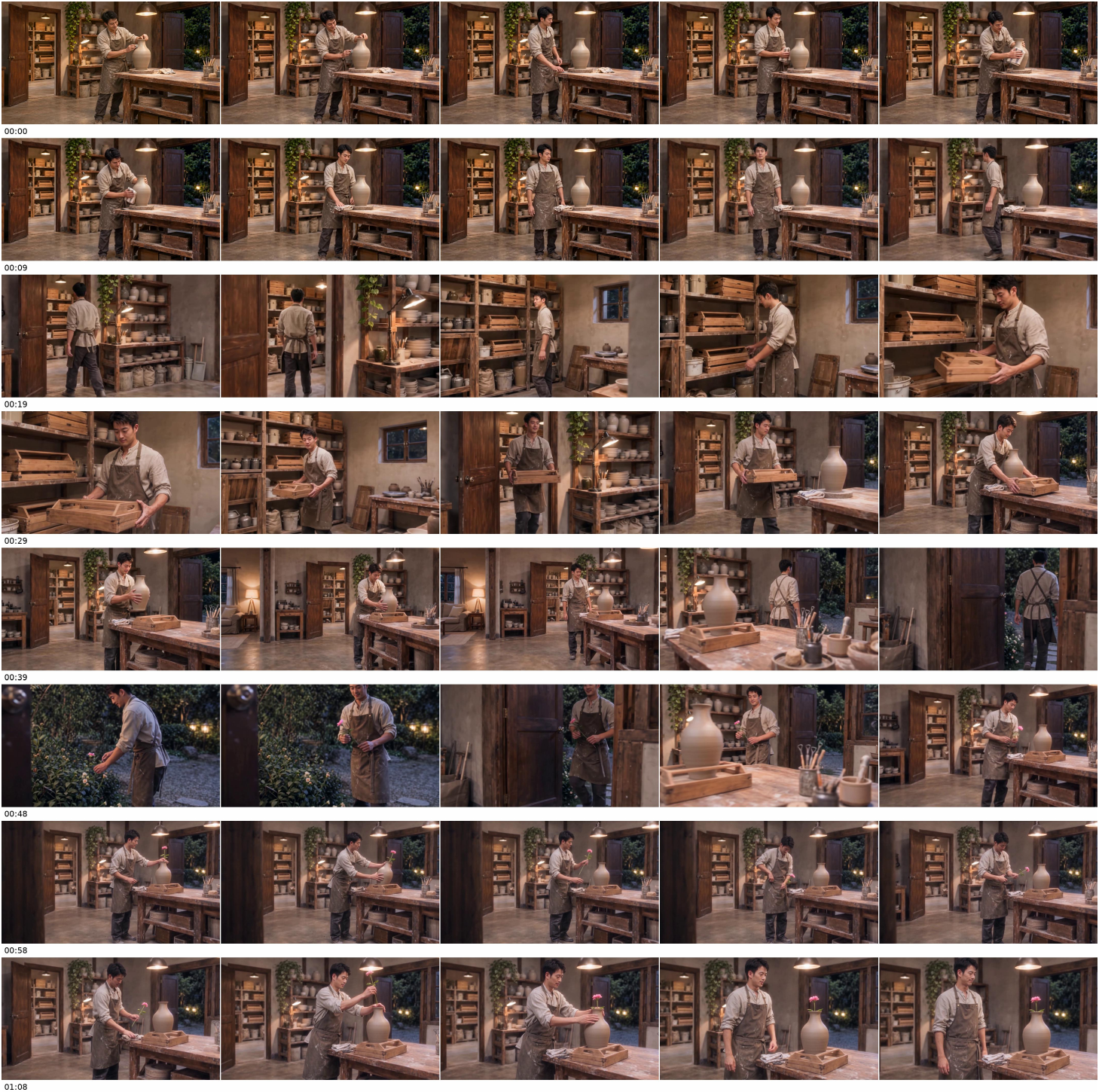}
  \caption{Pottery example from our screenplay dataset. \textbf{Screenplay:} Late at night in a warmly lit pottery workshop, a potter finishes a ceramic vase and wipes its surface with a cloth. Finding the display incomplete, he walks into the adjoining storage room, selects a wooden tray from the shelves, and carries it back to the workbench. He clears a place for the tray and positions the vase for display, then steps outside into the garden to pick a pink flower. Returning along the same path, he places the flower in the vase, but its long stem makes the arrangement unsteady. He removes the flower, trims the stem with scissors from his apron pocket, and reinserts it, gently adjusting its direction until the arrangement is balanced. Frames are ordered from left to right, then top to bottom.}
  \label{fig:supp_pottery}
\end{figure*}

\begin{figure*}[p]
  \centering
  \includegraphics[width=\textwidth]{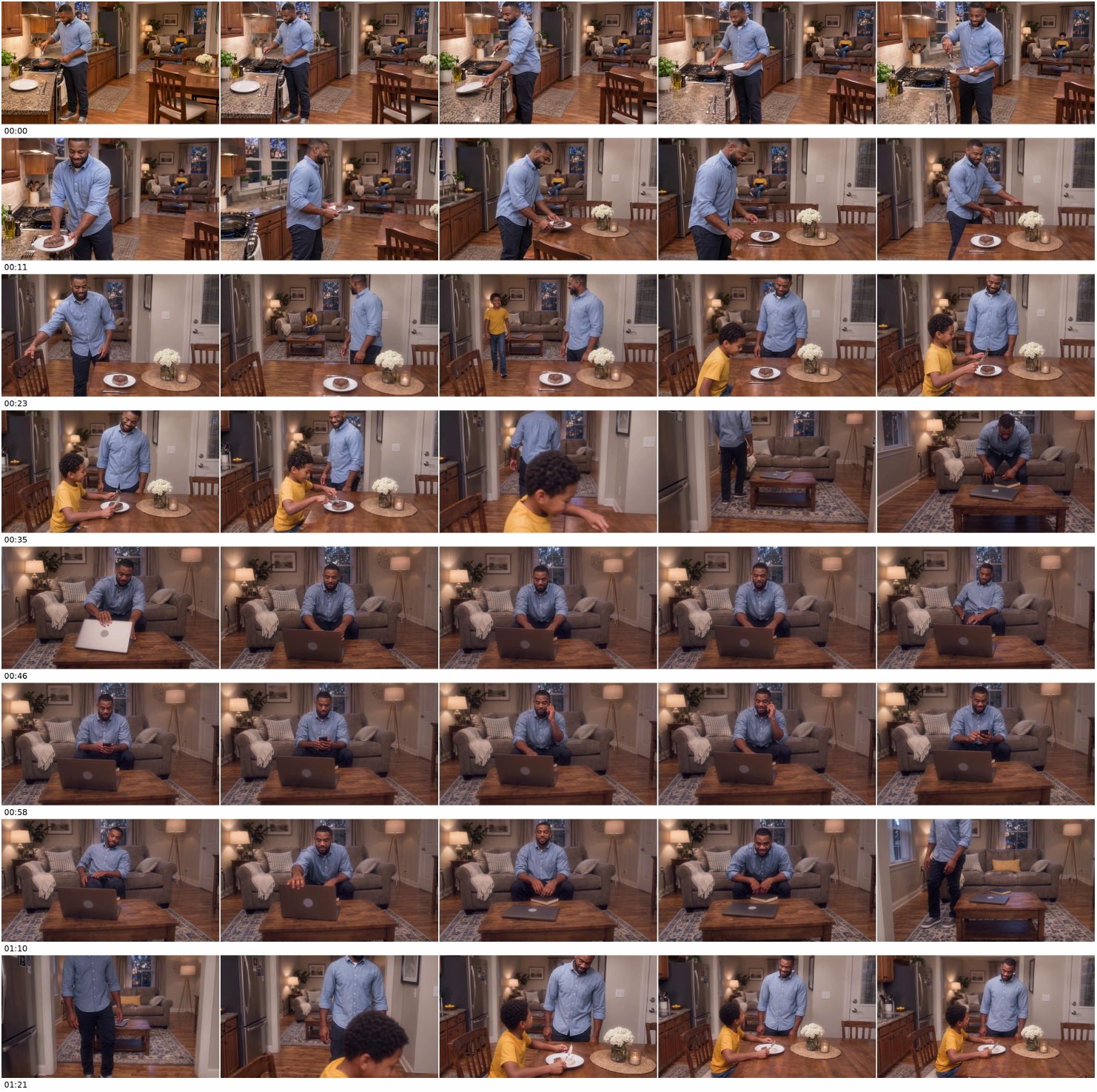}
  \caption{Long video generation involving meal preparation and family interactions. \textbf{Screenplay:} At dusk, a father finishes cooking a steak in the kitchen, transfers it to a plate, and carries it to the nearby dining table, where he arranges the cutlery. His son comes in from the living room, drawn by the meal. The father invites him to sit and affectionately pats his head as he begins eating. Leaving his son at the table, the father walks into the living room, sits on the sofa, and opens the laptop on the coffee table. He works for a while and makes a phone call, then puts away his phone and closes the laptop. Returning through the same passage, he finds the steak eaten and smiles warmly at his son. Frames are ordered from left to right, then top to bottom.}
  \label{fig:supp_eating}
\end{figure*}

\begin{figure*}[p]
  \centering
  \includegraphics[width=\textwidth]{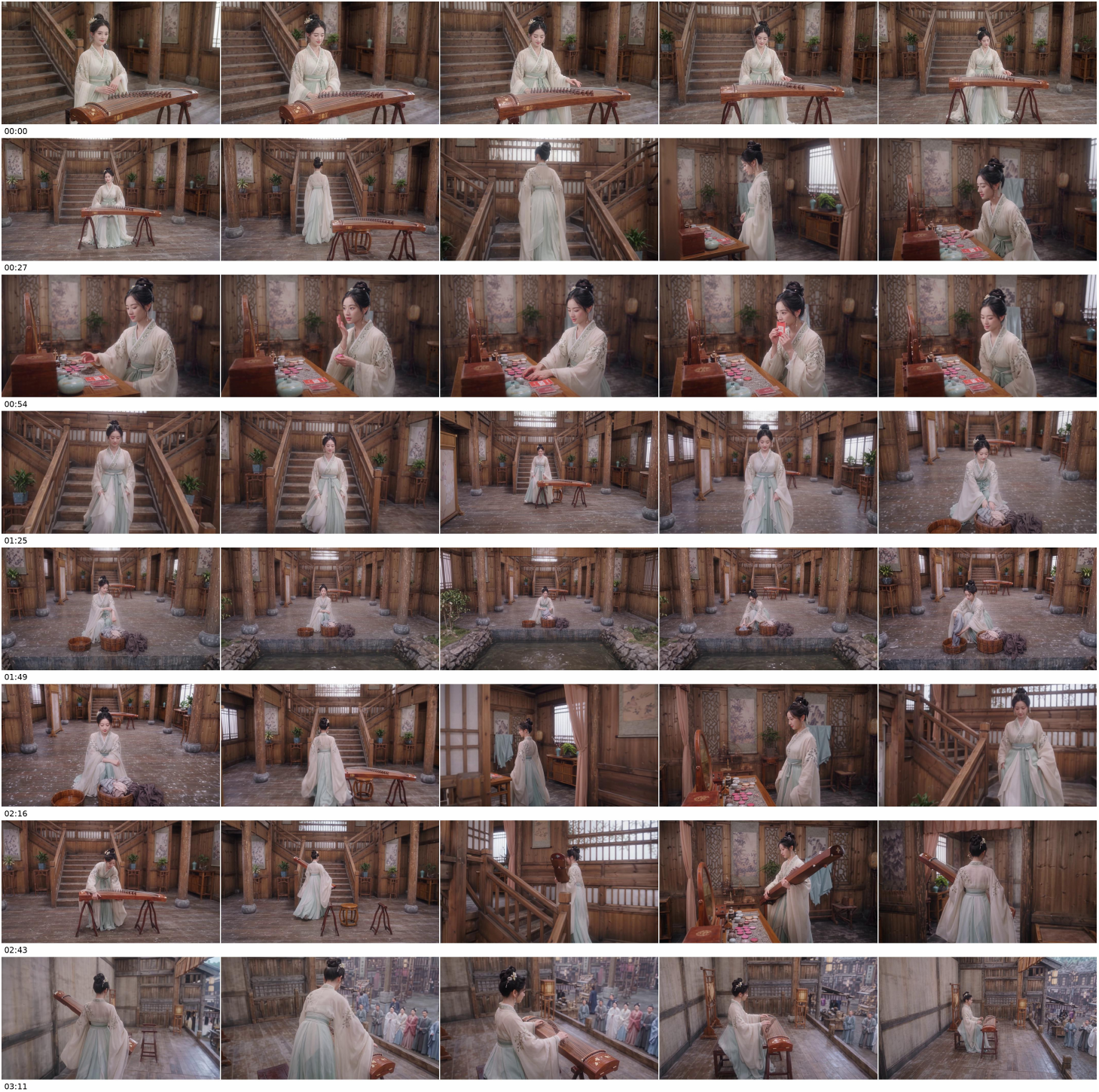}
  \caption{Long video generation across a wooden house and its surrounding outdoor spaces. \textbf{Screenplay:} Inside a traditional wooden house, a young woman in pale robes smooths her hair and plays the guzheng. She climbs the stairs to an upstairs dressing room, applies rouge to her cheeks, and gently presses a sheet of lip rouge between her lips. Returning downstairs, she brushes the instrument's strings before stepping into the courtyard. Beside a flowing stream, she rolls up her sleeves and washes the clothes waiting there. She then returns to the dressing room and straightens her robes in the mirror. Back in the main hall, she lifts the same guzheng and carries it upstairs, through the dressing room, to a stage overlooking the street. She sets the instrument on its stand, sits down, and performs for the gathered crowd, who applaud as she finishes. Frames are ordered from left to right, then top to bottom.}
  \label{fig:supp_muwu}
\end{figure*}

\begin{figure*}[p]
  \centering
  \includegraphics[width=\textwidth]{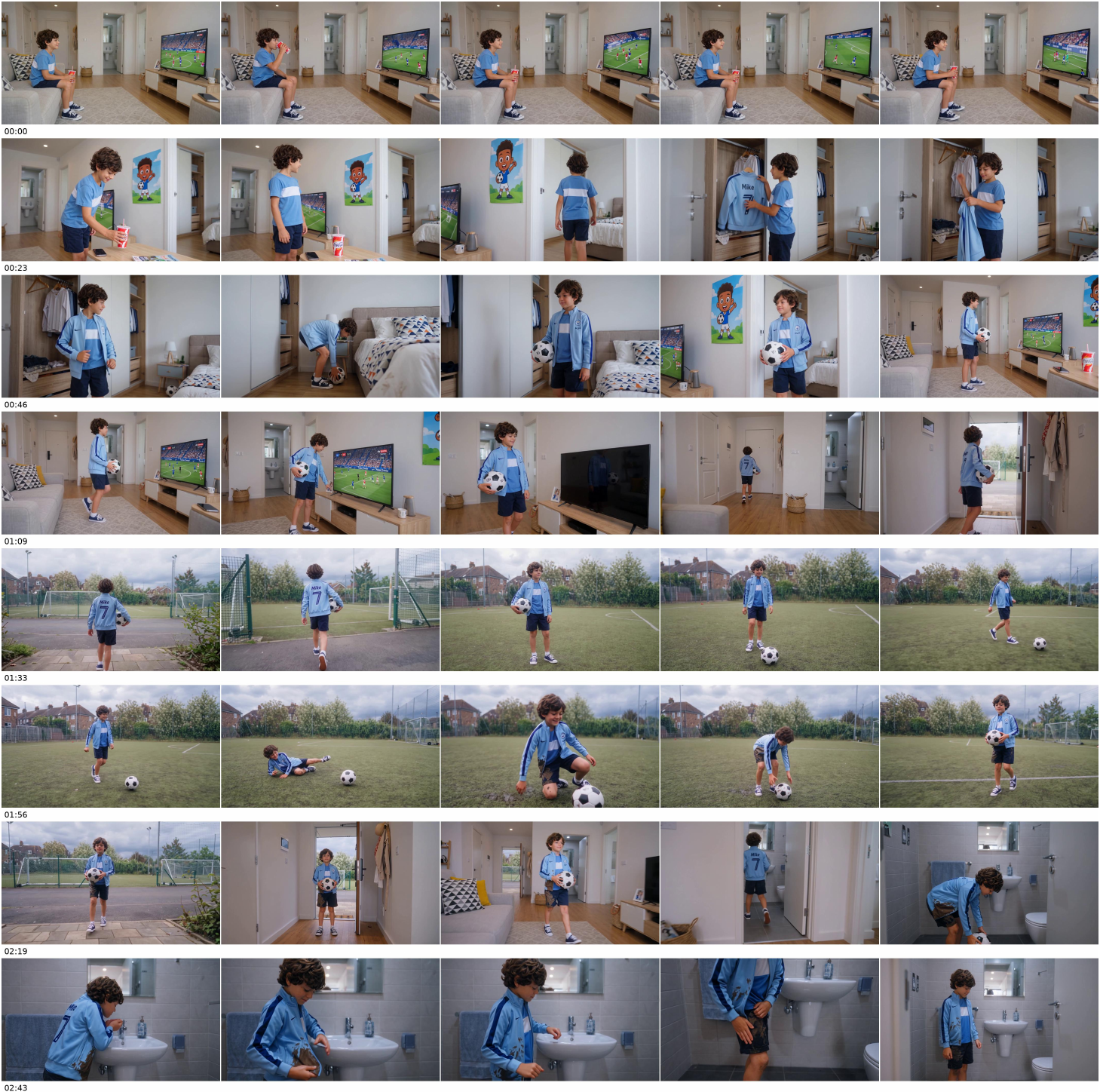}
  \caption{Long video generation following a football outing. \textbf{Screenplay:} Mike sits in a bright living room, sipping a drink while watching a football match. Inspired by the game and a football poster on the wall, he puts down his drink and enters the bedroom. He retrieves his number 7 jacket from the wardrobe, puts it on, and picks up the football beside the bed. Back in the living room, he warms up and switches off the television before heading through the front door to the pitch across the road. He plays enthusiastically, falls, and gets his clothes muddy, but happily resumes his adventure. Carrying the same ball, he returns home and enters the bathroom to wash his face and rub the dirt from his clothing. Frames are ordered from left to right, then top to bottom.}
  \label{fig:supp_football}
\end{figure*}

\begin{figure*}[p]
  \centering
  \includegraphics[width=\textwidth]{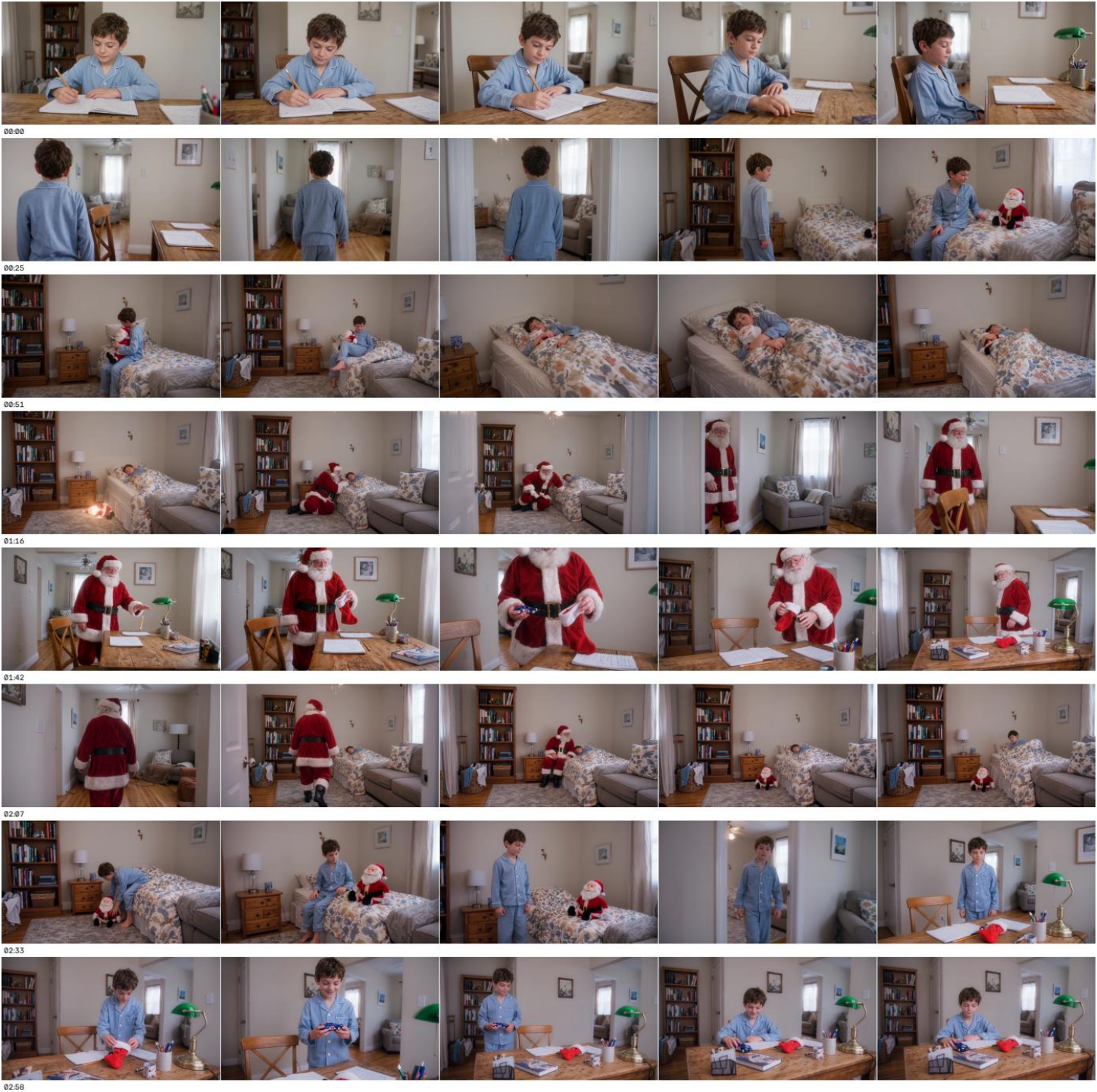}
  \caption{Long video generation involving a magical Christmas visit and a surprise gift. \textbf{Screenplay:} A boy finishes his homework in a sunlit study, then crosses the living room to his bedroom. He picks up a Santa doll from the bed, settles beneath the covers, and falls asleep holding it. As he turns in his sleep, the doll slips to the floor and magically becomes a kindly Santa Claus. Santa watches over the sleeping boy before walking to the study. He first employs a bit of magic. He then conjures a Christmas stocking and a toy racing car, places the car inside the stocking, and leaves it on the desk. Returning to the bedside, he transforms back into the original doll. The boy wakes, puts the doll on the bed, and returns to the study. Delighted to discover the gift, he takes out the racing car and happily rolls it across the desk. Frames are ordered from left to right, then top to bottom.}
  \label{fig:supp_christmas}
\end{figure*}

The following examples highlight EverWorld's ability to extend video generation beyond short interactions while maintaining a coherent world across prolonged journeys. The pottery case (Figure~\ref{fig:supp_pottery}) belongs to our screenplay dataset, while the remaining examples (Figures~\ref{fig:supp_eating}–\ref{fig:supp_christmas}) explore longer sequences with extended interactions and repeated traversal through connected indoor and outdoor spaces. These examples illustrate the value of shared world memory over longer horizons: previously established environments remain recognizable, and interaction outcomes inform later actions and revisits. The emphasis is on continuity throughout the journey, rather than similarity between opening and ending views alone.

\end{document}